\documentclass[11pt]{article}
\usepackage[preprint]{acl}
\usepackage{times}
\usepackage{latexsym}
\usepackage[T1]{fontenc}
\usepackage[utf8]{inputenc}
\usepackage{microtype}
\usepackage{inconsolata}
\usepackage{graphicx,capt-of}
\usepackage{amsmath,amssymb}
\usepackage{booktabs,tabularx,multirow}
\usepackage{xcolor}
\newcommand{\method}{StreamAffect}
\newcommand{\dataset}{StreamAffect-1000}

\newcommand{\NA}{\textsc{n/a}}
\definecolor{streamblue}{HTML}{456D90}
\definecolor{streamgray}{HTML}{F3F5F7}
\title{StreamAffect: Reading Emotion from a Language Model\protect\\While It Writes}
\author{Wentao Liu\textsuperscript{1,*}\qquad Siyu Song\textsuperscript{2,*}\qquad
        Biao Yuan\textsuperscript{3}\qquad Yu Zhang\textsuperscript{4}\\[2pt]
        \textbf{Youjia Li\textsuperscript{5}\qquad Xiaokun Wang\textsuperscript{6,\textdagger}\qquad
        Min Ji\textsuperscript{5,\textdagger}\qquad Ji Wang\textsuperscript{7,\textdagger}}\\[6pt]
        \small\begin{tabular}{@{}c@{}}
          \textsuperscript{1}Shanghai Institute of Innovation \qquad
          \textsuperscript{2}East China Normal University\\
          \textsuperscript{3}Anhui University \qquad
          \textsuperscript{4}Shanghai Jiaotong University \qquad
          \textsuperscript{5}Shanghai Tianyou Software Co., Ltd.\\
          \textsuperscript{6}Chabiyue (Shanghai) Information Technology Co., Ltd. \qquad
          \textsuperscript{7}Zhejiang Century Huatong Group Co., Ltd.
        \end{tabular}\\[6pt]
        \small\textsuperscript{*}Equal contribution.\qquad \textsuperscript{\textdagger}Corresponding authors.\\
        \footnotesize Xiaokun Wang (\href{mailto:chubbyue@163.com}{\texttt{chubbyue@163.com}})\quad
        Min Ji (\href{mailto:M.JI@t2cn.com}{\texttt{M.JI@t2cn.com}})\quad
        Ji Wang (\href{mailto:vipwj@iCloud.com}{\texttt{vipwj@iCloud.com}})}
\begin{document}
\maketitle
\begin{abstract}
Emotion moves within a reply. A speaker can open in regret, smile a clause later, and close with care, yet emotion analysis usually gives the finished text one label. We study \emph{streaming expressed-emotion analysis}: after every token, name the emotion the wording conveys, with its valence, arousal, and intensity. We annotate \textbf{\dataset{}}, 1,000 Chinese-dominant replies with 3,088 character-aligned emotion spans. At least two categories appear in 76.8\% of replies, and even the best single label per reply is wrong for 31\% of characters. To follow this movement, we read the language model itself. \textbf{DH-MCR}, a causal readout with about 8M parameters, turns the hidden states of a frozen model into an emotion trajectory and a judgment of the finished reply. On Qwen3.8-27B it reaches 53.34 character-aligned macro-F1, 6.40 points above the strongest encoder that re-reads every prefix (95\% CI [4.33, 8.38]). Its lead on finished replies also holds on 150 independently labeled replies, although readers agree only modestly ($\kappa=0.39$). On Qwen3.5-2B its accuracy is on par with the encoder. Because the states already exist, the readout adds 3.0--4.1\% to generation time at 27B, and replies finish 9.2--10.5\% sooner than with the encoder at 27B and 23.7--26.3\% sooner at 2B.
\end{abstract}
\section{Introduction}
\begin{figure*}[!t]
\centering
\includegraphics[width=\textwidth]{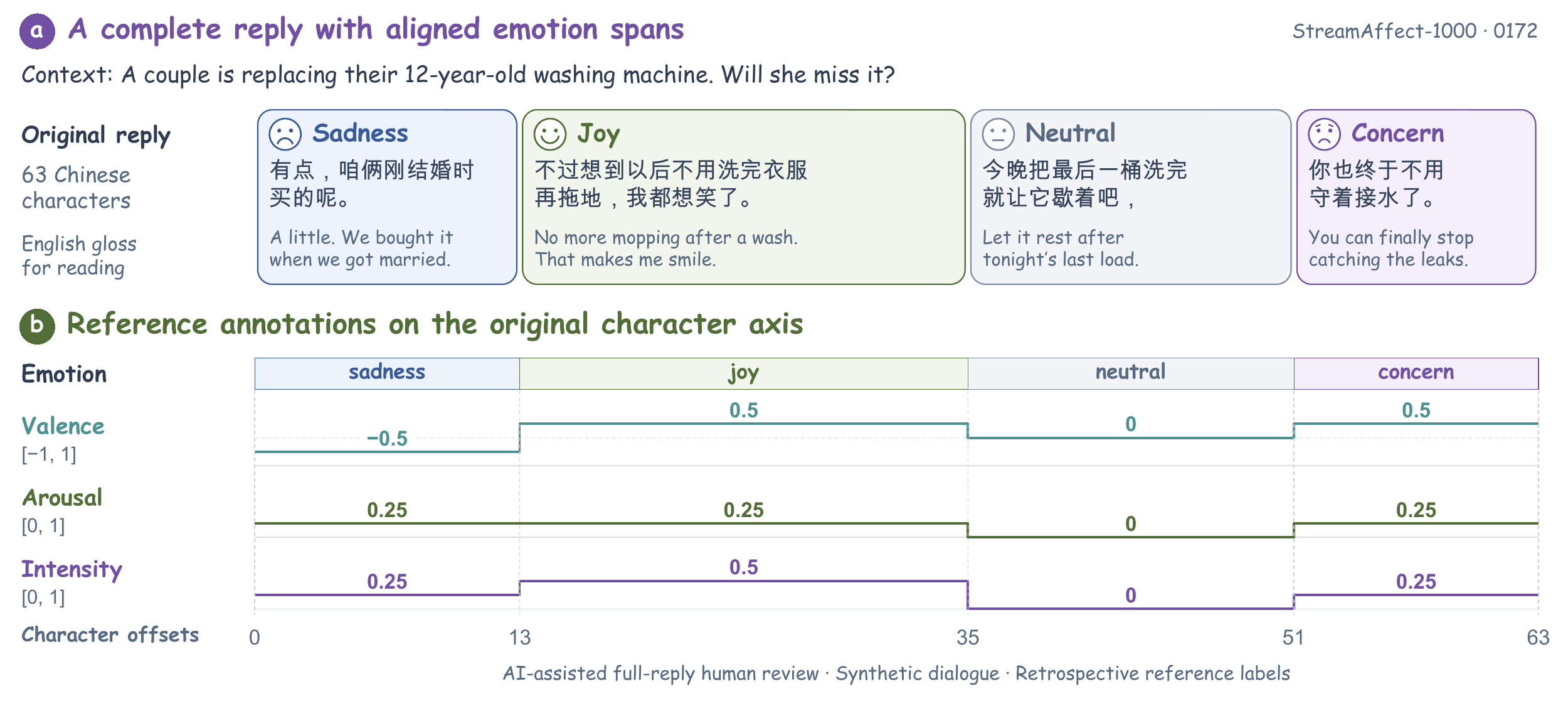}
\caption{One reply, four emotional states. The wife's complete answer from \dataset{} (sample \texttt{0172}, 63 Chinese characters) with its reference labels on the original character axis. English glosses aid reading. The dialogue is synthetic, and the labels are model-proposed and human-corrected; they are not predictions.}
\label{fig:annotation}
\end{figure*}

A couple is about to replace a leaking washing machine, and the husband asks his wife whether she will miss it. ``A little,'' she says. ``We bought it when we got married.'' Then she thinks of never mopping up after it again, and that makes her smile. She proposes one last load tonight, and ends with him: he can finally stop catching the leaks. In 63 Chinese characters the reply passes through sadness, joy, a neutral plan, and concern (Figure~\ref{fig:annotation}). Which emotion does it express? Any single answer is wrong for most of the text.

Emotion analysis has mostly asked for that single answer, about a sentence, an utterance, or a review. The question suits text that arrives whole. A conversational language model writes one token at a time, and a voice or an avatar that performs its reply has to choose a tone before the last word is known. For such a system, one label at the end comes too late and says too little.

We therefore study \emph{streaming expressed-emotion analysis}. After each token of a reply, a system sees the dialogue context and the text so far, and predicts a distribution over ten emotions together with valence, arousal, and expression intensity. The target is the emotion carried by the speaker's own wording. It is neither the user's state nor an emotion that the reply merely quotes: a calm account of someone's angry remark does not itself express anger.

The obvious solution is to run a classifier on every visible prefix. It reads the beginning of the reply again and again, and at each step it rebuilds an understanding of the context that the generator already has. To choose the next word, the generator must represent what has been said and how. We ask whether the emotion of a reply can be read directly from these states, for which emotions this works, and what it costs.

Our answer is a small readout on a frozen model. The \textbf{Dual-Horizon Multi-Band Causal Readout (DH-MCR)} combines hidden states from four depths at each token, carries them forward with a recurrent layer, and updates the local emotion. When the reply ends, it also judges the reply as a whole. We train it on Qwen3.5-2B, Llama-3.1-8B-Instruct, and Qwen3.8-27B, and compare it with multilingual encoders fine-tuned to re-read each prefix and with prompting. Our contributions are:
\begin{itemize}\setlength{\itemsep}{1pt}\setlength{\parskip}{0pt}
\item \textbf{A task that follows emotion through a reply.} We define token-level tracking of expressed emotion and show why one label is not enough. On the same 27B model, tracking scores 8.50 macro-F1 points higher than labeling every character with the model's own judgment of the finished reply.
\item \textbf{A resource with emotion in motion.} \dataset{} contains 1,000 replies with 3,088 character-aligned spans, pre-labeled by a language model and corrected through human review, and a second, independent annotation of 150 replies.
\item \textbf{A readout from the generator's own states.} With about 8M trained parameters, DH-MCR on Qwen3.8-27B exceeds the best prefix encoder by 6.40 points in character-aligned macro-F1, mostly on fear, anger, and sadness. On the 2B model the difference is within sampling error.
\item \textbf{Emotion at little extra cost.} The readout adds 3.0--4.1\% to generation time at 27B and 6.4--8.7\% at 2B, less than any of the encoders we test.
\end{itemize}

\section{Related Work}
\paragraph{From one label to many.}
Emotion resources have grown finer in their labels while the labeled unit has stayed a complete text. GoEmotions distinguishes 27 categories plus neutral \citep{demszky-etal-2020-goemotions}, BRIGHTER covers 28 languages with multiple labels per text \citep{muhammad-etal-2025-brighter}, and EmoBank and Chinese EmoBank rate valence and arousal \citep{buechel-hahn-2017-emobank,lee2022chinese}. Multiple labels say which emotions a text contains but not where. Work below the sentence level comes closer: SpanEmo casts classification as span prediction \citep{alhuzali-ananiadou-2021-spanemo}, and SEER asks language models to locate the evidence for an emotion \citep{sampath-etal-2025-seer}. Our spans cover the whole reply, and they serve as the reference for predictions made before the reply is complete.

\paragraph{Emotion across turns, and within one.}
Conversation benchmarks such as DailyDialog \citep{li-etal-2017-dailydialog}, MELD \citep{poria-etal-2019-meld}, and CPED \citep{chen2022cped} label dialogue turns, and systems from fine-tuned encoders \citep{kim2021emoberta} to instruction-tuned language models \citep{lei2024instructerc,liu2024emollms} follow emotion from turn to turn. We follow it inside a single turn. The closest streaming work we know of is on video, where \citet{wang-etal-2026-emotion} predict emotion from incomplete audiovisual evidence and ask when an early prediction can be trusted. Our input is text written by a language model, and the writer's own states are available to the reader.

\paragraph{What language models know about emotion.}
Hidden states of language models encode emotion. Prior work describes its geometry \citep{reichman2026emotions}, its consistency across datasets and prompts \citep{maheswaran-desarkar-2026-unified}, and its emergence in middle layers and persistence over later tokens \citep{zhang2025decoding}. \citet{watawana2026discriminative} find that light discriminative heads on SpeechLLM states are a practical alternative to generating labels. These studies ask what the states contain. We ask whether they are good enough to follow expressed emotion token by token, under a strictly causal protocol and against encoders that see the same prefixes.

\section{Emotion in Motion: Task and Data}
\label{sec:method}
\subsection{Streaming Expressed Emotion}
Let $C$ be the dialogue context and $y_{1:T}$ a reply. At step $t$ only $(C, y_{1:t})$ is visible. The output is $e_t = (\mathbf{p}_t, v_t, a_t, s_t)$, where $\mathbf{p}_t \in \Delta^{9}$ is a distribution over \textit{neutral, joy, sadness, anger, fear, surprise, disgust, concern, curiosity,} and \textit{confusion}, $v_t \in [-1, 1]$ is valence, and $a_t, s_t \in [0, 1]$ are arousal and expression intensity. Intensity is separate from class probability because a reply can express mild concern unambiguously.

Predictions are causal: text after step $t$ cannot change $e_t$. The reference labels are not. Annotators read the full reply, so a later negation or quotation may inform how they label an earlier span. We therefore measure \emph{agreement of online predictions with retrospective local labels}, not the impression a reader would form from the prefix alone. Labels are attached to Unicode characters, so the reference does not depend on a tokenizer.

\subsection{\dataset{}}
\label{sec:data}
\paragraph{Sources.} \dataset{} contains 1,000 single-turn dialogues from 440 prompt families, and 970 of the replies are predominantly Chinese. The replies were written by language models: 700 dialogues were generated from scenario briefs by \texttt{gpt-6.1-sol}, 201 replies by the same model for individually written prompts, and 99 replies come from Magpie data produced by Qwen2-72B-Instruct. None were sampled from the backbones we evaluate.

\paragraph{Annotation.} \texttt{gpt-6.1-sol} proposed spans with a category and V/A/I values. A human reviewer then read the full reply, corrected the proposal, and confirmed the final annotation. Each reply has one reviewer. In the 700 generated dialogues, the reviewer changed at least one label or boundary in 42\% of replies. The result is 3,088 spans, 3.09 per reply (guidelines in Appendix~\ref{app:annotation}).

\paragraph{Overlap with training.} The replies share no identifier or normalized text with the training data. Ten of the 1,000 replies served as demonstrations in teacher prompts. We report results on all of them and check that excluding these ten does not change the main comparison (Appendix~\ref{app:annotation}).

\subsection{How Emotion Moves within a Reply}
\label{sec:motion}
\begin{figure}[t]
\centering\includegraphics[width=\linewidth]{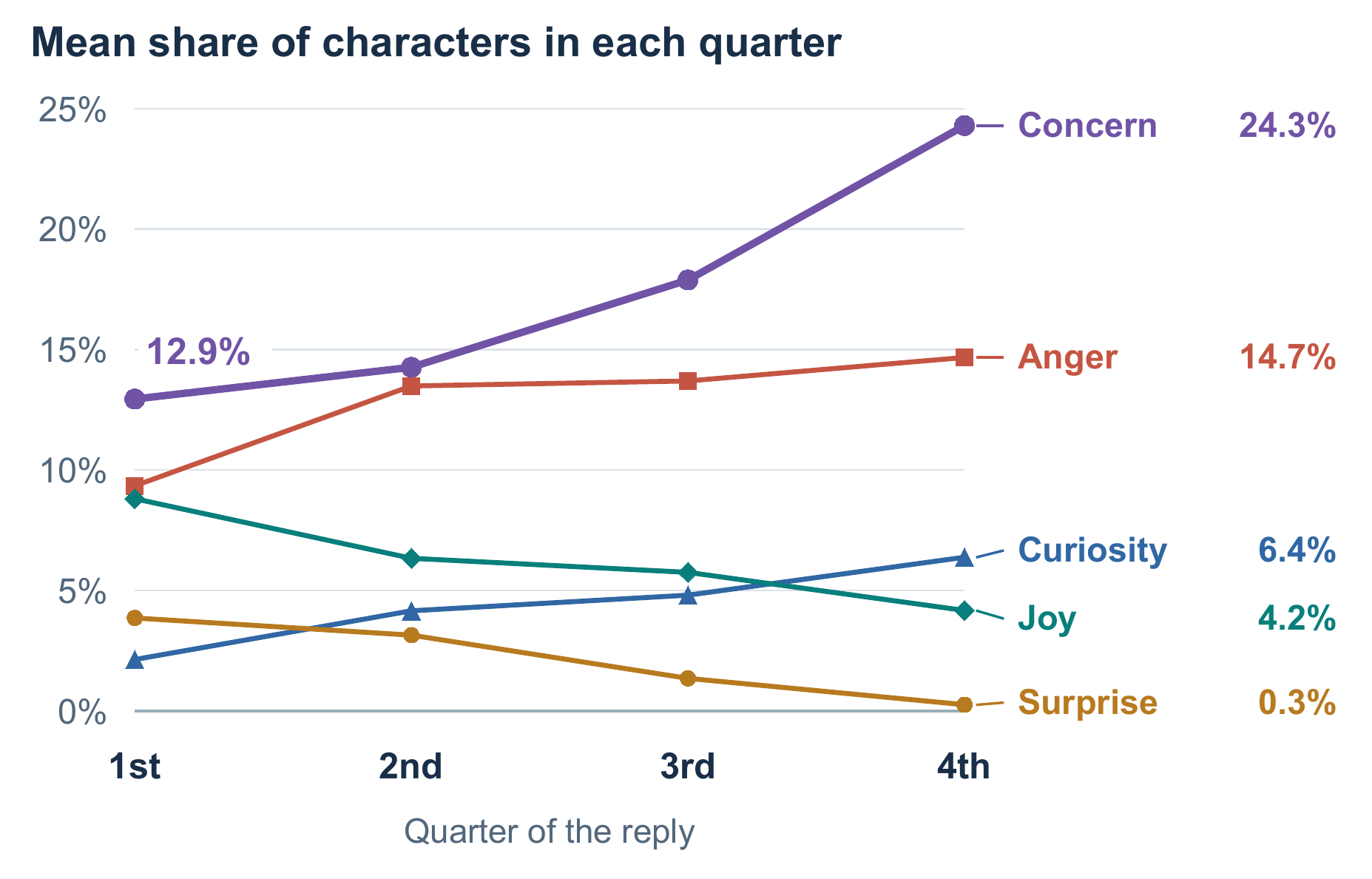}
\caption{Where five emotions occur in the replies of \dataset{}. Each point is the share of characters with that reference label in one quarter of the reply, averaged over replies. Neutral falls from 48.3\% to 42.4\%.}
\label{fig:trajectory}
\end{figure}
\paragraph{Replies are mixed.} At least two categories appear in 76.8\% of replies, and 46.1\% express two or more emotions besides neutral. More than half (54.8\%) end in a different category from the one they open with. If we give each reply the single label that fits it best, chosen with the reference in hand, that label is still wrong for 31\% of characters.

\paragraph{The movement has a direction.} Surprise belongs to openings and nearly disappears by the last quarter, and joy recedes with it (Figure~\ref{fig:trajectory}). Concern moves the other way: its share grows from 12.9\% of characters in the first quarter to 24.3\% in the last (+11.3 points [8.8, 13.9]). Curiosity and anger also rise. Many replies react first and turn to the listener later, as the wife does in Figure~\ref{fig:annotation}. These are patterns of generated dialogue, and we do not assume that human conversation shares them.

\subsection{Do Readers Agree?}
\label{sec:agreement}
A second annotator, who saw neither the model suggestions nor the existing labels, annotated 150 replies sampled at random within source and dominant emotion. With equal reply weight, the two annotations agree on 57.9\% of characters (Cohen's $\kappa=0.39$ [0.33, 0.46]) and correlate at $r=0.45$ for valence, $0.52$ for arousal, and $0.54$ for intensity. Where both mark an emotion, they choose the same one for 68\% of characters. The harder question is whether a mild emotion is there at all. The second annotator left 59\% of characters neutral, against 46\% in the reference, and read 75\% of the characters labeled as concern as neutral. Even so, concern grows toward the end of the reply in both annotations. One reviewer was more consistent with their own labels: on 36 replies annotated first without and later with suggestions, the two passes agree on 76.2\% of characters ($\kappa=0.62$). Appendix~\ref{app:annotation} gives details and scores systems against the independent labels.

\section{Reading Emotion from Generation States}
\label{sec:dhmcr}
\begin{figure*}[!t]
\centering
\includegraphics[width=\textwidth]{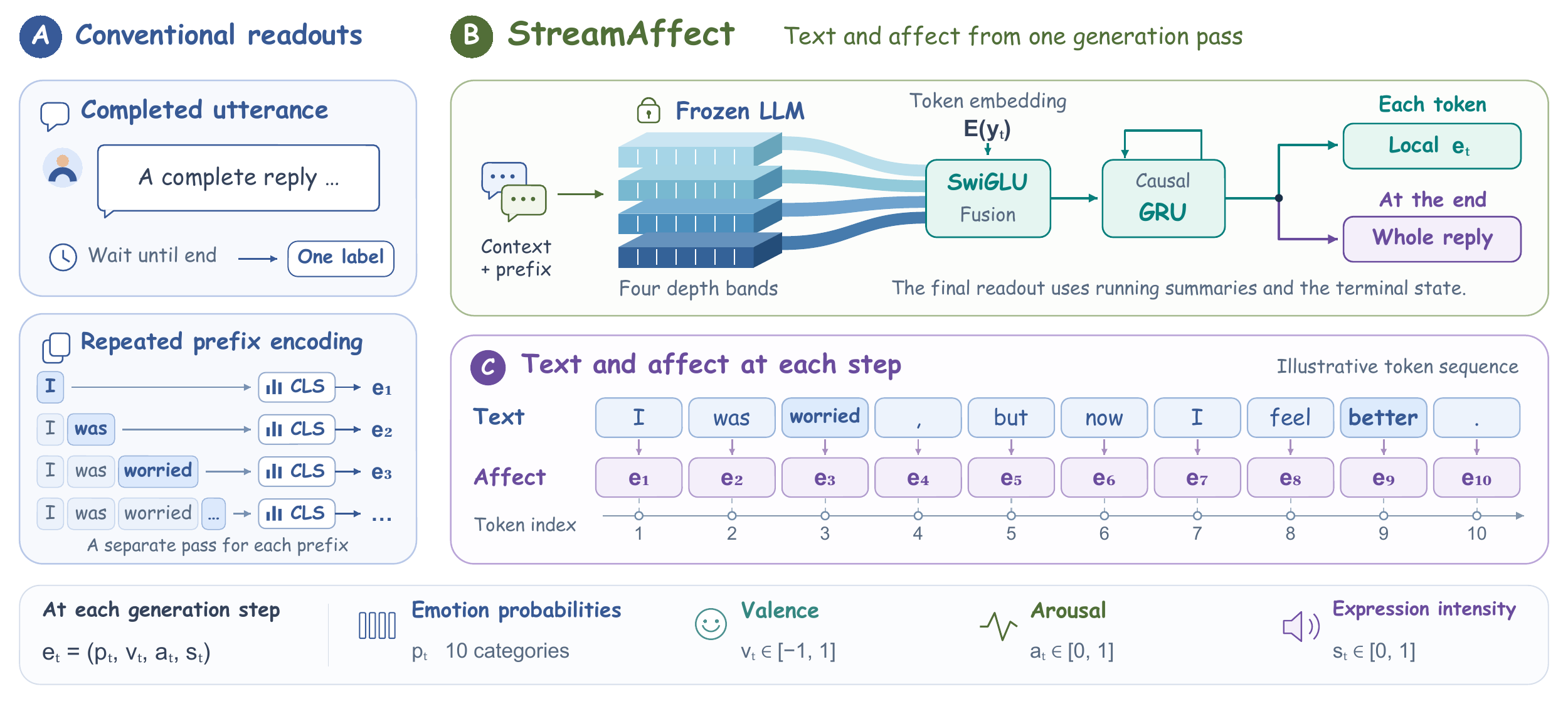}
\caption{(A) An external classifier waits for the full reply or re-encodes each prefix. (B) StreamAffect reuses generation states to predict emotion at each token and at the end of the reply. (C) Each token shares an index with its affect vector. Tokens and outputs are illustrative.}
\label{fig:streaming}
\end{figure*}

A generator that has just produced a token holds two things an emotion reader needs: a representation of the context and of everything said so far. DH-MCR reads both without changing the generator (Figure~\ref{fig:streaming}). It works at two horizons, the current token and the finished reply (diagram in Appendix~\ref{app:dhmcr-details}).

\paragraph{Multi-band state aggregation.}
For token $y_t$ we use the hidden states $h^{\ell}_{t-1}$ that produced it and its frozen embedding $E(y_t)$. Layers are grouped into four depth bands, with two layers per band at 2B and one per band at 8B and 27B (Appendix~\ref{app:dhmcr-details}). Each state is layer-normalized, and band $b$ projects a softmax-weighted sum:
\begin{equation}
 g_{t,b} = W_b \sum_{\ell \in b} \alpha_{b,\ell}\,\mathrm{LN}_{\ell}(h^{\ell}_{t-1}) + a_b .
\end{equation}

\paragraph{Per-token prediction.}
A SwiGLU block fuses the four band projections with the projected token embedding, its change from the previous token, and the state at the end of the prompt. A residual causal GRU \citep{cho-etal-2014-learning}, reset for each reply, carries information across tokens. Separate adapters output the class distribution and V/A/I.

\paragraph{Whole-reply prediction.}
The emotion of a finished reply is not always the average of its moments, because a brief but salient span can vanish in a mean. Each task therefore maintains four running summaries of its adapter states $z_t$, weighted by the number of newly visible characters $c_t$ and a learned salience score:
\begin{equation}
 \bar{z}_j(T) = \frac{\sum_{t=1}^{T} c_t \exp\!\big(r_j(z_t)\big)\, z_t}
                     {\sum_{t=1}^{T} c_t \exp\!\big(r_j(z_t)\big)} .
\end{equation}
The first summary fixes $r_1 \equiv 0$, which gives character weighting, and the other three learn $r_j$. At the end of the reply, a residual head reads the four summaries, the state after the final token, and its difference from the prompt-end state, and corrects the character-weighted average of the token outputs. Memory does not grow with reply length. The heads have 8.04M (2B), 7.35M (8B), and 7.89M (27B) parameters.

\paragraph{Training.}
\label{sec:curriculum}
The backbone stays frozen. Stage~1 trains on utterance labels from CPED, GoEmotions, and the DAIR.AI emotion dataset \citep{dair2026emotion}, with valence--arousal replay from EmoBank and CVAT. Stage~2 adds span supervision on 11,300 training replies labeled offline by a language-model teacher, while continuing the public objectives. The local loss combines soft cross-entropy over the ten classes, a binary non-neutral term, and masked V/A/I regression, applied both per token and per reply. An auxiliary term asks the token state to predict the next hidden state. Stage~3 refines the whole-reply readout and calibrates it on development data. Appendix~\ref{app:dhmcr-details} gives schedules and selection rules.

\section{Experimental Setup}
\paragraph{Backbones and supervision.}
We freeze Qwen3.5-2B and Qwen3.8-27B \citep{qwen2026modelcards}, both in non-thinking mode, and Llama-3.1-8B-Instruct \citep{dubey2024llama3}. The two Qwen models differ in generation as well as size, so we do not read their gap as a pure effect of scale. Evaluation replies are fixed texts, and we obtain hidden states by feeding each reply through the backbone with teacher forcing. The timing study in Section~\ref{sec:time} uses live generation.

\begin{table*}[t]
\centering\small\setlength{\tabcolsep}{3pt}
\begin{tabular}{lrrrrrr}\toprule
\multicolumn{7}{l}{\textit{(a) Per-token updates, character-aligned scoring}}\\
Method & Acc.$\uparrow$ & F1$\uparrow$ & Non-neut.F1$\uparrow$ & V MAE$\downarrow$ & A MAE$\downarrow$ & I MAE$\downarrow$\\
\midrule
XLM-R utterance +VA & 46.39 & 31.51 & 61.44 & 0.2514 & 0.1171 & 0.1568\\
XLM-R prefix-1 +VA & 43.26 & 29.77 & 72.50 & 0.2607 & 0.1137 & 0.1610\\
XLM-R prefix-128 +VA & 52.45 & 39.63 & 65.74 & 0.2351 & 0.1191 & 0.1534\\
mmBERT prefix-128 +VA & 57.80 & 46.94 & 68.67 & 0.2033 & 0.1069 & 0.1400\\
mDeBERTa prefix-128 +VA & 54.61 & 42.11 & 64.59 & 0.2168 & 0.1169 & 0.1517\\
Chinese-Emotion-Small & 29.69 & 18.21 & 60.06 & \NA & \NA & \NA\\
Qwen3.5-2B DH-MCR & 59.44 & 48.79 & 73.30 & 0.1836 & \textbf{0.0949} & 0.1278\\
Llama-3.1-8B DH-MCR & 61.54 & 51.95 & 72.54 & 0.1767 & 0.0994 & 0.1295\\
Qwen3.8-27B DH-MCR & \textbf{63.11} & \textbf{53.34} & \textbf{75.06} & \textbf{0.1699} & 0.0990 & \textbf{0.1256}\\
\midrule
\multicolumn{7}{l}{\textit{(b) Whole-reply scoring}}\\
Method & Acc.$\uparrow$ & F1$\uparrow$ & Concern R$\uparrow$ & V MAE$\downarrow$ & A MAE$\downarrow$ & I MAE$\downarrow$\\
\midrule
XLM-R utterance +VA & 53.10 & 36.36 & 49.43 & 0.1782 & 0.0678 & 0.0938\\
XLM-R prefix-1 +VA & 43.70 & 26.44 & 25.29 & 0.1991 & 0.0807 & 0.1182\\
XLM-R prefix-128 +VA & 51.50 & 32.83 & 43.68 & 0.1911 & 0.0933 & 0.1234\\
mmBERT prefix-128 +VA & 54.90 & 36.71 & 33.91 & 0.1700 & 0.0787 & 0.1131\\
mDeBERTa prefix-128 +VA & 53.20 & 34.07 & 43.68 & 0.1841 & 0.0955 & 0.1329\\
Chinese-Emotion-Small & 28.10 & 17.39 & 63.79 & \NA & \NA & \NA\\
Qwen3.5-2B zero-shot & 47.10 & 29.81 & 13.79 & 0.2532 & 0.2794 & 0.3658\\
Qwen3.8-27B zero-shot & 53.10 & 52.92 & \textbf{83.33} & 0.1757$^{\dagger}$ & 0.2273$^{\dagger}$ & 0.3445$^{\dagger}$\\
Qwen3.5-2B five-shot & 40.00 & 35.19 & 59.77 & 0.1951 & 0.1254 & 0.1816\\
Qwen3.8-27B five-shot & 57.40 & 53.12 & 75.29 & 0.1345$^{\dagger}$ & 0.1567$^{\dagger}$ & 0.2279$^{\dagger}$\\
Llama-3.1-8B zero-shot & 28.70 & 32.46 & 47.70 & 0.3613$^{\dagger}$ & 0.4556$^{\dagger}$ & 0.5927$^{\dagger}$\\
Llama-3.1-8B five-shot & 41.20 & 39.69 & 52.30 & 0.1703$^{\dagger}$ & 0.1701$^{\dagger}$ & 0.2128$^{\dagger}$\\
Qwen3.5-2B DH-MCR & 60.50 & 48.34 & 14.37 & 0.1311 & \textbf{0.0612} & 0.0817\\
Llama-3.1-8B DH-MCR & 64.80 & 53.90 & 33.91 & 0.1114 & 0.0646 & 0.0865\\
Qwen3.8-27B DH-MCR & \textbf{68.60} & \textbf{56.04} & 41.95 & \textbf{0.1080} & 0.0633 & \textbf{0.0793}\\
\bottomrule\end{tabular}
\caption{Results on \dataset{}. F1 and accuracy are percentages. (a) Predictions after each token, scored on the characters it reveals. (b) One prediction per finished reply; DH-MCR uses its whole-reply readout. Concern R is recall on the 174 concern replies. $\dagger$: MAE on parseable outputs only (991 and 989 replies for zero- and five-shot Qwen3.8-27B, 849 and 971 for Llama-3.1-8B), excluded from the ranking.}
\label{tab:main}\end{table*}

\paragraph{Comparators.}
External encoders receive the dialogue context and the visible prefix at every token. We fine-tune XLM-R-base \citep{conneau-etal-2020-unsupervised} with utterance-level supervision, one supervised prefix per reply (\textit{prefix-1}), or up to 128 (\textit{prefix-128}), and train mmBERT-base \citep{marone2026mmbert} and mDeBERTa-v3-base \citep{he2023debertav3} with prefix-128. They use the same local training pool as DH-MCR and the same type of V/A replay (\textit{+VA}). We also evaluate an off-the-shelf Chinese emotion classifier \citep{lin2024chinese} and zero- and five-shot prompting of all three backbones for the finished reply. The five demonstrations come from training data, and unparseable outputs count as errors.

\paragraph{Evaluation.}
Local predictions are scored on the characters that each token reveals, with equal weight per reply. Whole-reply predictions are scored against a reference aggregated from the spans. We report ten-class macro-F1, non-neutral detection F1, and MAE for V/A/I. Public evaluation uses MELD (2,610 English utterances), Chinese BRIGHTER (2,642 texts, multi-label, thresholds tuned on 200 development texts), the CVAS sentences of Chinese EmoBank (2,583) \citep{lee2022chinese,nycu2026chinese}, and the English EmoBank test split (1,000). For streaming on public text, we also score MELD and CVAS after 25\%, 50\%, and 75\% of each text. Confidence intervals are paired 95\% bootstrap intervals from 2,000 resamples of prompt families on \dataset{}, dialogues on MELD, and texts elsewhere. They are conditional on the trained checkpoints. Where we report three training seeds, we give mean $\pm$ standard deviation.

\section{Results}
\subsection{Can Hidden States Follow Emotion?}
\label{sec:local}
Yes, and at 27B better than any encoder that re-reads the text (Table~\ref{tab:main}a). mmBERT is the strongest encoder at 46.94 macro-F1. DH-MCR on Qwen3.8-27B reaches 53.34, a gain of 6.40 points [4.33, 8.38], and its three seeds average $53.00\pm1.18$. Llama-3.1-8B reaches 51.95. With Qwen3.5-2B the gain over mmBERT is 1.85 points with an interval of [$-$0.34, 3.86], and three seeds average $48.26\pm0.85$, so we do not claim an advantage at this size. All three readouts also have lower V/A/I error than every encoder. Weighting tokens rather than characters equally leaves the scores almost unchanged (48.82 at 2B and 53.42 at 27B). Among the encoders, supervision on many prefixes matters: it raises XLM-R by 8.12 points over utterance supervision.

\paragraph{Following beats summarizing.}
Is tracking needed, or would a good label at the end do? We take each system's own judgment of the finished reply and assign it to every character. This label has seen the complete text, while the tracker never sees the future. It still loses 8.50 macro-F1 points to tracking for the 27B readout [6.51, 10.76], 8.77 at 2B [6.84, 10.71], and 15.50 for mmBERT [12.95, 18.25]. There is also room above the tracker: the best-fitting single label of Section~\ref{sec:motion}, which is chosen with the reference in hand, reaches 58.21 macro-F1.

\paragraph{Turning points.}
The reference contains 1,921 points where the emotion changes. We count a change as followed if the prediction matches the new emotion before the reference changes again. The 27B readout follows 76.1\% of them, with a mean lag of 5.8 characters, compared with 70.7\% and 7.2 characters for mmBERT. The 2B readout follows 70.4\% with a lag of 7.0. This responsiveness has a price: within stable reference spans, the 27B readout changes its label at 4.7\% of character positions and mmBERT at 3.3\%. An interface may therefore need smoothing.

\begin{table}[t]
\centering\small\setlength{\tabcolsep}{3.5pt}
\begin{tabular}{lrrrrr}\toprule
Emotion & Share & mmBERT & 2B & 27B & $\Delta$\\\midrule
neutral & 43.3 & 70.3 & 71.7 & \textbf{73.3} & +3.0\\
concern & 17.4 & 34.9 & 32.0 & \textbf{42.0} & +7.1\\
anger & 12.8 & 49.8 & 59.7 & \textbf{66.7} & +16.9\\
joy & 6.2 & 51.5 & 54.0 & \textbf{57.0} & +5.5\\
sadness & 5.1 & 41.9 & 50.5 & \textbf{56.8} & +14.9\\
curiosity & 4.4 & \textbf{59.6} & 51.5 & 51.8 & $-$7.8\\
confusion & 3.4 & 39.5 & 42.6 & \textbf{44.6} & +5.1\\
fear & 2.9 & 34.2 & 45.4 & \textbf{56.7} & +22.5\\
disgust & 2.4 & \textbf{44.4} & 38.5 & 42.2 & $-$2.2\\
surprise & 2.1 & \textbf{43.3} & 42.0 & 42.4 & $-$0.9\\
\bottomrule\end{tabular}
\caption{Character-aligned F1 (\%) per emotion on \dataset{} for mmBERT prefix-128 and DH-MCR on the two Qwen backbones. Share is the percentage of reference mass; $\Delta$ is 27B minus mmBERT.}
\label{tab:per-emotion}
\end{table}

\begin{table*}[t]
\centering\small\setlength{\tabcolsep}{3pt}
\begin{tabular}{lrrrrrr}\toprule
Method & MELD Acc.$\uparrow$ & F1(7)$\uparrow$ & BR F1(6)$\uparrow$ & F1(5)$\uparrow$ & CVAS V$\downarrow$ & A$\downarrow$\\
\midrule
XLM-R utterance +VA & 45.48 & 23.62 & 43.71 & 48.51 & 0.2129 & 0.1318\\
XLM-R prefix-1 +VA & 48.66 & 19.90 & 41.31 & 45.91 & 0.2145 & 0.1400\\
XLM-R prefix-128 +VA & 48.43 & 19.37 & 40.00 & 46.54 & 0.2118 & 0.1234\\
mmBERT prefix-128 +VA & 46.36 & 31.12 & 46.37 & 51.60 & 0.2006 & \textbf{0.1220}\\
mDeBERTa prefix-128 +VA & \textbf{50.84} & 26.58 & 39.65 & 43.29 & 0.2431 & 0.1241\\
Chinese-Emotion-Small & \NA & \NA & \NA & 38.98 & \NA & \NA\\
Training-median constant & \NA & \NA & \NA & \NA & 0.3062 & 0.1295\\
Qwen3.5-2B DH-MCR & 38.28 & 31.10 & 43.42 & 47.17 & 0.2078 & 0.1245\\
Llama-3.1-8B DH-MCR & 40.15 & 36.29 & 48.88 & 50.79 & 0.2204 & 0.1239\\
Qwen3.8-27B DH-MCR & 45.48 & \textbf{37.91} & \textbf{51.60} & \textbf{55.15} & \textbf{0.1985} & 0.1222\\
\bottomrule\end{tabular}
\caption{Transfer to complete public texts. MELD systems choose among ten categories, and F1 averages the seven that MELD annotates. BRIGHTER (BR) is scored on its six emotions and on the five shared with Chinese-Emotion-Small. CVAS columns are valence and arousal MAE.}
\label{tab:public}\end{table*}

\begin{table*}[t]
\centering\small\setlength{\tabcolsep}{5pt}
\begin{tabular}{lrrrrrrrr}\toprule
 & \multicolumn{4}{c}{MELD macro-F1 (7 classes)$\uparrow$} & \multicolumn{4}{c}{CVAS valence MAE$\downarrow$}\\
\cmidrule(lr){2-5}\cmidrule(lr){6-9}
Visible text & 25\% & 50\% & 75\% & 100\% & 25\% & 50\% & 75\% & 100\%\\\midrule
mDeBERTa prefix-128 & 18.45 & 19.50 & 21.74 & 26.58 & 0.3174 & 0.2979 & 0.2704 & 0.2431\\
mmBERT prefix-128 & 22.50 & 24.61 & 26.48 & 31.12 & \textbf{0.2839} & \textbf{0.2661} & \textbf{0.2312} & 0.2006\\
Qwen3.5-2B DH-MCR & 25.26 & 26.73 & 28.78 & 31.10 & 0.2992 & 0.2839 & 0.2632 & 0.2078\\
Llama-3.1-8B DH-MCR & \textbf{27.38} & \textbf{32.29} & 33.73 & 36.29 & 0.2970 & 0.2882 & 0.2603 & 0.2204\\
Qwen3.8-27B DH-MCR & 27.19 & 31.77 & \textbf{34.49} & \textbf{37.91} & 0.2965 & 0.2770 & 0.2542 & \textbf{0.1985}\\
\bottomrule\end{tabular}
\caption{Predictions from partial public texts. Each system sees only the first 25--100\% of the text; the reference is the label of the complete text.}
\label{tab:public-prefix}
\end{table*}

\subsection{Loud Emotions and Quiet Ones}
\label{sec:which}
The gains are not spread evenly (Table~\ref{tab:per-emotion}). The 27B readout improves on mmBERT for seven of ten categories, and most for fear (+22.5), anger (+16.9), and sadness (+14.9). For anger and sadness, precision and recall both rise. mmBERT is better on curiosity ($-$7.8 for DH-MCR), disgust ($-$2.2), and surprise ($-$0.9).

Concern is the quiet one, and it is hard for every system. It often sounds like calm advice, and the 27B readout predicts neutral on 53\% of concern characters, the largest single confusion in the data. None of our Stage~1 classification corpora contains a concern label, which may contribute. But people disagree at the same place: the second annotator also read most of these characters as neutral (Section~\ref{sec:agreement}). Part of the error therefore lies in the boundary between caring and informing, and not only in the model.

\subsection{Judging the Finished Reply}
\label{sec:whole}
On complete replies (Table~\ref{tab:main}b), the 27B readout has the highest accuracy (68.60 against 57.40 for five-shot prompting of the same model) and the lowest valence and intensity error. Its macro-F1 is 56.04 for the main checkpoint, but the three-seed mean of $53.75\pm2.02$ is close to the 53.12 of five-shot prompting. The two also err differently. Prompted Qwen3.8-27B finds 75--83\% of concern replies, while DH-MCR finds 42\% with 74\% precision. On Llama-3.1-8B, whose prompted outputs are weaker, DH-MCR gains 14.21 macro-F1 points over five-shot prompting of the same weights. The lead over mmBERT also appears without the model-assisted reference: against the independent labels on 150 replies, the 27B readout reaches 68.0 accuracy and mmBERT 60.0 (+8.0 [0.6, 15.4]; Appendix~\ref{app:annotation}).

\subsection{Beyond Our Own Data}
\label{sec:public}
\paragraph{Complete texts.}
Without further training, the 27B readout has the highest macro-F1 on both public classification corpora (Table~\ref{tab:public}). It exceeds mmBERT by 6.79 points on MELD [3.90, 9.58] and by 5.23 on six-class BRIGHTER [2.52, 8.01]. The 2B readout matches mmBERT on MELD and varies widely on BRIGHTER across seeds ($47.27\pm3.43$, with 43.42 for the main checkpoint). MELD accuracy favors mDeBERTa, with 50.84 against 45.48, partly because DH-MCR may predict categories that MELD lacks. When we restrict the 27B readout to the seven MELD classes, it reaches 56.67 accuracy and 40.94 macro-F1. On CVAS, 27B and mmBERT are statistically indistinguishable for valence (difference $-$0.002 [$-$0.006, 0.002]) and arousal.

\begin{figure*}[t]
\centering
\includegraphics[width=0.84\linewidth]{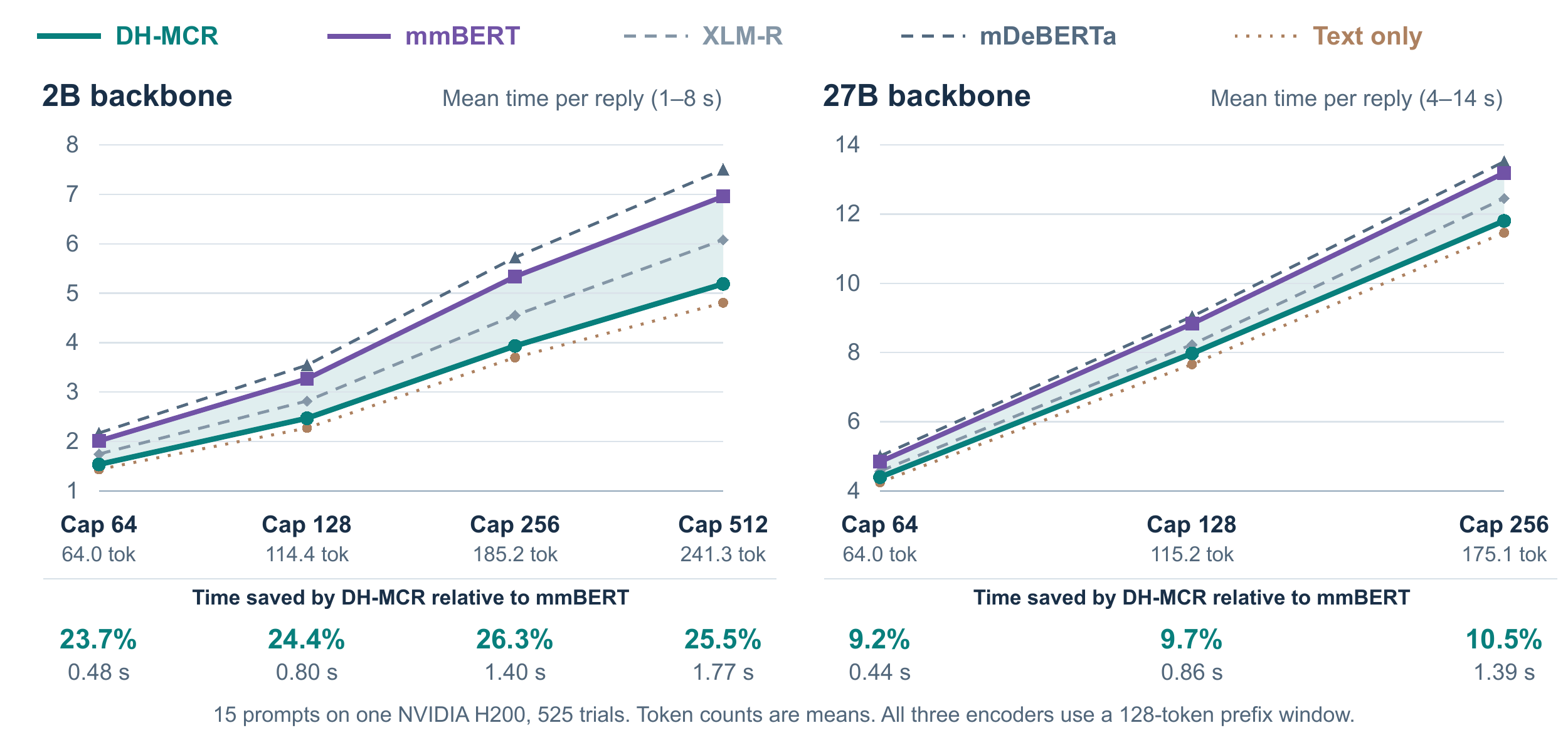}
\caption{Mean end-to-end time per reply over 15 development prompts on one GPU (525 trials). All systems generate identical tokens for a given prompt and cap. Shading and labels show the time saved by DH-MCR relative to mmBERT.}
\label{fig:time-saved}
\end{figure*}
\paragraph{Partial texts.}
The advantage is already there when only part of the text has been written (Table~\ref{tab:public-prefix}). On MELD, all three readouts exceed mmBERT at 25\%, 50\%, and 75\% of the utterance, by 2.1 to 8.0 points, and with half of it the 8B and 27B readouts already score above mmBERT on the whole. Chinese valence regression shows the opposite: mmBERT has the lowest error at every partial length, and the 27B readout draws level only when the sentence is complete. The early advantage thus holds for categories and does not extend to this dimensional task. On complete English EmoBank sentences, the 8B and 27B readouts predict valence better than mmBERT (MAE 0.0906 and 0.0941 against 0.1024), whereas mmBERT has the lowest arousal error (Appendix~\ref{app:public-extra}).

\subsection{What the Readout Needs}
\label{sec:whole-readout-ablation}
\begin{table}[t]
\centering\footnotesize\setlength{\tabcolsep}{2.6pt}
\begin{tabular}{@{}lrrrrr@{}}\toprule
Variant & Local$\uparrow$ & Whole$\uparrow$ & V$\downarrow$ & MELD$\uparrow$ & BR$\uparrow$\\\midrule
27B, 3 seeds & 53.00 & 53.75 & .1696 & 36.72 & 50.74\\
\quad std. & 1.18 & 2.02 & .0007 & 1.16 & 0.81\\
2B, 3 seeds & 48.26 & 47.27 & .1851 & 31.56 & 47.27\\
\quad std. & 0.85 & 1.16 & .0037 & 0.79 & 3.43\\
\midrule
2B, main run & 48.79 & 48.34 & .1836 & 31.10 & 43.42\\
$-$ depth bands & 43.12 & 45.12 & .2010 & 25.22 & 50.00\\
$-$ GRU & 45.91 & 48.77 & .1927 & 30.06 & 52.11\\
$-$ token emb. & 48.79 & 46.64 & .1809 & 33.67 & 50.87\\
$-$ prompt state & 49.60 & 49.97 & .1917 & 28.54 & 47.48\\
$-$ Stage~1 & 49.71 & 46.72 & .1843 & 32.39 & 45.34\\
\bottomrule\end{tabular}
\caption{Seed variation and single-run component ablations at 2B. Local, Whole, and V (local valence MAE) are on \dataset{}. MELD and six-class BRIGHTER (BR) are macro-F1.}
\label{tab:component-ablation}
\end{table}

Table~\ref{tab:component-ablation} removes one component at a time at 2B. Each ablation is a single run, so we interpret only gaps that are large relative to seed variation. Depth matters most. Reading the last layer alone instead of four depth bands, with matched parameters, lowers local F1 to 43.12, 5.14 points below the three-seed mean, which fits earlier findings that emotion is encoded most strongly in middle layers \citep{zhang2025decoding}. Memory comes second: removing the recurrent layer costs 2.35 points. We find no comparable benefit from the sampled-token embedding, the prompt-end state, or Stage~1 pretraining: without them local F1 is 48.79, 49.60, and 49.71. BRIGHTER scores vary too much across seeds to rank these variants. For finished replies, the terminal readout is better than character-weighted pooling of the same token predictions on all four corpora at both sizes, by a small margin on \dataset{} (+1.02 and +0.50) and a larger one on MELD at 27B (+4.72; Appendix~\ref{app:whole-readout}).

\subsection{What It Costs}
\label{sec:time}
We time greedy generation on one NVIDIA H200 for 15 prompts, with caps of 64--512 tokens at 2B and 64--256 at 27B (Figure~\ref{fig:time-saved}, Appendix~\ref{app:http}). DH-MCR adds 6.4--8.7\% to text-only generation at 2B and 3.0--4.1\% at 27B. Compared with running mmBERT on each prefix, it shortens the reply by 23.7--26.3\% at 2B and 9.2--10.5\% at 27B. XLM-R is the fastest encoder but less accurate; against it the savings are 12.0--14.7\% and 3.1--5.2\%. The absolute saving grows with reply length, reaching 1.77 seconds over mmBERT at the 512-token cap. Because generation itself dominates at 27B, reuse matters most for small backbones and long replies.

Updating at every token is itself useful. In an earlier study with a simpler readout, holding each prediction until the next sentence boundary reduced local macro-F1 from 42.83 to 30.70 at 2B and from 45.21 to 31.63 at 27B, before counting any computation delay (Appendix~\ref{app:earlier}).

\section{Conclusion}
The wife in our opening example does not have one emotion about her washing machine, and neither do most of the replies we studied. Emotion analysis can follow such movement while the text is being written, and the hidden states of a language model already hold much of what is needed. Read from Qwen3.8-27B, a small causal readout tracks emotion within replies better than encoders that re-read every prefix, mainly for fear, anger, and sadness, and it transfers to partial MELD utterances. Read from Qwen3.5-2B, it is as accurate as the best encoder and faster. Two limits remain. An encoder still predicts valence better from partial Chinese sentences, and quiet concern is mostly taken for neutral by our models, as it often is by a second human reader. The next step is therefore as much about annotation as about models: several readers per reply, who label the emotion as the text unfolds.

\section*{Limitations}
\paragraph{Reference labels.}
Annotators saw complete replies, so our scores measure agreement with a retrospective reading and not with the impression at each prefix. Each reply was corrected by one reviewer who started from model suggestions, which can anchor the labels. Agreement with an independent second annotator is modest ($\kappa=0.39$ on 150 replies) and lowest for fear, surprise, and concern, so absolute scores on these categories depend on whose reading serves as reference. The 150 replies had one independent annotator, disagreements were not adjudicated, and only whole-reply predictions were scored against the independent labels. The same language model wrote most of the replies, proposed their labels, and labeled the local training data. Trained systems may therefore gain from matching its labeling habits, an advantage that prompted models do not share. Whole-reply references are aggregated from spans and were not elicited separately.

\paragraph{Data.}
\dataset{} is mostly Chinese, single-turn, and written by language models, and it may not represent multi-turn or human-written text. The movement we describe in Section~\ref{sec:motion} may partly reflect how the scenarios were written. Public test results had been seen before the final model was fixed, so the public sets are not untouched tests. CVAT, used in training, and CVAS come from the same resource. The ten categories are not exhaustive. Concern, curiosity, and confusion overlap with communicative functions, and a softmax output cannot represent co-occurring emotions.

\paragraph{Comparisons.}
We evaluate fixed replies with teacher forcing, not replies sampled from each backbone. The backbones differ in family, precision, and selected layers. Encoders differ from DH-MCR in size, tokenizer, and training schedule. Only the Qwen readouts were trained with three seeds; the encoders, the Llama readouts, and all ablations are single runs, and bootstrap intervals do not include training variance. Timing covers batch-one decoding on one hardware and software stack and excludes network and rendering delays.

\section*{Ethical Considerations}
\method{} predicts the emotion that generated text conveys. Its output is not evidence that a language model has feelings, and it should not be used to infer a user's psychological state. Emotional expression varies across cultures and settings. Errors on calm supportive language are common in our results and could matter in sensitive conversations. Labels proposed by a language model can pass its biases to both the reference and the trained readout, so we keep the original suggestions separate from the human corrections. Public corpora retain their licenses and attribution. Any release of \dataset{} will follow a review of source licenses, annotator consent, and personal information.

\section*{Acknowledgements}
\textbf{Use of generative AI.} We used generative AI tools as an assistive aid in the preparation of this manuscript, specifically for proofreading, grammar checking, and language refinement to improve clarity and readability. All research ideas, experimental designs, theoretical claims, and final content were conceived, verified, and approved by the authors.

\bibliography{references}

@inproceedings{demszky-etal-2020-goemotions,
    title = "{G}o{E}motions: A Dataset of Fine-Grained Emotions",
    author = "Demszky, Dorottya  and
      Movshovitz-Attias, Dana  and
      Ko, Jeongwoo  and
      Cowen, Alan  and
      Nemade, Gaurav  and
      Ravi, Sujith",
    editor = "Jurafsky, Dan  and
      Chai, Joyce  and
      Schluter, Natalie  and
      Tetreault, Joel",
    booktitle = "Proceedings of the 58th Annual Meeting of the {A}ssociation for {C}omputational {L}inguistics",
    month = jul,
    year = "2020",
    address = "Online",
    publisher = "Association for Computational Linguistics",
    url = "https://aclanthology.org/2020.acl-main.372/",
    doi = "10.18653/v1/2020.acl-main.372",
    pages = "4040--4054"
}

@inproceedings{poria-etal-2019-meld,
    title = "{MELD}: A Multimodal Multi-Party Dataset for Emotion Recognition in Conversations",
    author = "Poria, Soujanya  and
      Hazarika, Devamanyu  and
      Majumder, Navonil  and
      Naik, Gautam  and
      Cambria, Erik  and
      Mihalcea, Rada",
    editor = "Korhonen, Anna  and
      Traum, David  and
      M{\`a}rquez, Llu{\'i}s",
    booktitle = "Proceedings of the 57th Annual Meeting of the {A}ssociation for {C}omputational {L}inguistics",
    month = jul,
    year = "2019",
    address = "Florence, Italy",
    publisher = "Association for Computational Linguistics",
    url = "https://aclanthology.org/P19-1050/",
    doi = "10.18653/v1/P19-1050",
    pages = "527--536"
}

@inproceedings{buechel-hahn-2017-emobank,
    title = "{E}mo{B}ank: Studying the Impact of Annotation Perspective and Representation Format on Dimensional Emotion Analysis",
    author = "Buechel, Sven  and
      Hahn, Udo",
    editor = "Lapata, Mirella  and
      Blunsom, Phil  and
      Koller, Alexander",
    booktitle = "Proceedings of the 15th Conference of the {E}uropean Chapter of the {A}ssociation for {C}omputational {L}inguistics: Volume 2, Short Papers",
    month = apr,
    year = "2017",
    address = "Valencia, Spain",
    publisher = "Association for Computational Linguistics",
    url = "https://aclanthology.org/E17-2092/",
    pages = "578--585"
}

@inproceedings{conneau-etal-2020-unsupervised,
    title = "Unsupervised Cross-lingual Representation Learning at Scale",
    author = "Conneau, Alexis  and
      Khandelwal, Kartikay  and
      Goyal, Naman  and
      Chaudhary, Vishrav  and
      Wenzek, Guillaume  and
      Guzm{\'a}n, Francisco  and
      Grave, Edouard  and
      Ott, Myle  and
      Zettlemoyer, Luke  and
      Stoyanov, Veselin",
    editor = "Jurafsky, Dan  and
      Chai, Joyce  and
      Schluter, Natalie  and
      Tetreault, Joel",
    booktitle = "Proceedings of the 58th Annual Meeting of the {A}ssociation for {C}omputational {L}inguistics",
    month = jul,
    year = "2020",
    address = "Online",
    publisher = "Association for Computational Linguistics",
    url = "https://aclanthology.org/2020.acl-main.747/",
    doi = "10.18653/v1/2020.acl-main.747",
    pages = "8440--8451"
}

@inproceedings{li-etal-2017-dailydialog,
    title = "{D}aily{D}ialog: A Manually Labelled Multi-turn Dialogue Dataset",
    author = "Li, Yanran  and
      Su, Hui  and
      Shen, Xiaoyu  and
      Li, Wenjie  and
      Cao, Ziqiang  and
      Niu, Shuzi",
    editor = "Kondrak, Greg  and
      Watanabe, Taro",
    booktitle = "Proceedings of the Eighth International Joint Conference on Natural Language Processing (Volume 1: Long Papers)",
    month = nov,
    year = "2017",
    address = "Taipei, Taiwan",
    publisher = "Asian Federation of Natural Language Processing",
    url = "https://aclanthology.org/I17-1099/",
    pages = "986--995"
}

@article{dubey2024llama3,
  title={The Llama 3 Herd of Models},
  author={Grattafiori, Aaron and Dubey, Abhimanyu and Jauhri, Abhinav and Pandey, Abhinav and Kadian, Abhishek and Al-Dahle, Ahmad and Letman, Aiesha and Mathur, Akhil and Schelten, Alan and Vaughan, Alex and others},
  journal={arXiv preprint arXiv:2407.21783},
  year={2024}
}

@inproceedings{cho-etal-2014-learning,
    title = "Learning Phrase Representations using {RNN} Encoder{--}Decoder for Statistical Machine Translation",
    author = {Cho, Kyunghyun  and
      van Merri{\"e}nboer, Bart  and
      Gulcehre, Caglar  and
      Bahdanau, Dzmitry  and
      Bougares, Fethi  and
      Schwenk, Holger  and
      Bengio, Yoshua},
    editor = "Moschitti, Alessandro  and
      Pang, Bo  and
      Daelemans, Walter",
    booktitle = "Proceedings of the 2014 Conference on Empirical Methods in Natural Language Processing ({EMNLP})",
    month = oct,
    year = "2014",
    address = "Doha, Qatar",
    publisher = "Association for Computational Linguistics",
    url = "https://aclanthology.org/D14-1179/",
    doi = "10.3115/v1/D14-1179",
    pages = "1724--1734"
}

@inproceedings{muhammad-etal-2025-brighter,
    title = "{BRIGHTER}: {BRI}dging the Gap in Human-Annotated Textual Emotion Recognition Datasets for 28 Languages",
    author = "Muhammad, Shamsuddeen Hassan  and
      Ousidhoum, Nedjma  and
      Abdulmumin, Idris  and
      Wahle, Jan Philip  and
      Ruas, Terry  and
      Beloucif, Meriem  and
      de Kock, Christine  and
      Surange, Nirmal  and
      Teodorescu, Daniela  and
      Ahmad, Ibrahim Said  and
      Adelani, David Ifeoluwa  and
      Aji, Alham Fikri  and
      Ali, Felermino D. M. A.  and
      Alimova, Ilseyar  and
      Araujo, Vladimir  and
      Babakov, Nikolay  and
      Baes, Naomi  and
      Bucur, Ana-Maria  and
      Bukula, Andiswa  and
      Cao, Guanqun  and
      Tufi{\~n}o, Rodrigo  and
      Chevi, Rendi  and
      Chukwuneke, Chiamaka Ijeoma  and
      Ciobotaru, Alexandra  and
      Dementieva, Daryna  and
      Gadanya, Murja Sani  and
      Geislinger, Robert  and
      Gipp, Bela  and
      Hourrane, Oumaima  and
      Ignat, Oana  and
      Lawan, Falalu Ibrahim  and
      Mabuya, Rooweither  and
      Mahendra, Rahmad  and
      Marivate, Vukosi  and
      Panchenko, Alexander  and
      Piper, Andrew  and
      Ferreira, Charles Henrique Porto  and
      Protasov, Vitaly  and
      Rutunda, Samuel  and
      Shrivastava, Manish  and
      Udrea, Aura Cristina  and
      Wanzare, Lilian Diana Awuor  and
      Wu, Sophie  and
      Wunderlich, Florian Valentin  and
      Zhafran, Hanif Muhammad  and
      Zhang, Tianhui  and
      Zhou, Yi  and
      Mohammad, Saif M.",
    editor = "Che, Wanxiang  and
      Nabende, Joyce  and
      Shutova, Ekaterina  and
      Pilehvar, Mohammad Taher",
    booktitle = "Proceedings of the 63rd Annual Meeting of the {A}ssociation for {C}omputational {L}inguistics (Volume 1: Long Papers)",
    month = jul,
    year = "2025",
    address = "Vienna, Austria",
    publisher = "Association for Computational Linguistics",
    url = "https://aclanthology.org/2025.acl-long.436/",
    doi = "10.18653/v1/2025.acl-long.436",
    pages = "8895--8916",
    ISBN = "979-8-89176-251-0"
}

@misc{kim2021emoberta,
 author = {Taewoon Kim and Piek Vossen},
 title = {{EmoBERTa}: Speaker-Aware Emotion Recognition in Conversation with {RoBERTa}},
 year = {2021},
 howpublished = {arXiv preprint arXiv:2108.12009},
 url = {https://arxiv.org/abs/2108.12009}
}

@misc{lei2024instructerc,
 author = {Shanglin Lei and Guanting Dong and Xiaoping Wang and Keheng Wang and Runqi Qiao and Sirui Wang},
 title = {{InstructERC}: Reforming Emotion Recognition in Conversation with Multi-task Retrieval-Augmented Large Language Models},
 year = {2024},
 note = {arXiv:2309.11911, version 6},
 url = {https://arxiv.org/abs/2309.11911v6}
}

@inproceedings{reichman2026emotions,
 author = {Benjamin Reichman and Adar Avsian and Larry Heck},
 title = {Emotions Where Art Thou: Understanding and Characterizing the Emotional Latent Space of Large Language Models},
 booktitle = {International Conference on Learning Representations},
 year = {2026},
 url = {https://proceedings.iclr.cc/paper_files/paper/2026/hash/51fa846f6b6b463144736fc3c3481f8c-Abstract-Conference.html}
}

@misc{watawana2026discriminative,
 author = {Hasindri Watawana and Sergio Burdisso and Esa{\'u} Villatoro-Tello and Manjunath K E and Kadri Hacioglu and Petr Motlicek and Andreas Stolcke},
 title = {From Generative to Discriminative: Lightweight Adaptation of {SpeechLLMs} for Multimodal Emotion Recognition},
 year = {2026},
 note = {arXiv:2609.20081, version 2},
 url = {https://arxiv.org/abs/2609.20081v2}
}

@misc{nycu2026chinese,
 author = {{NYCU NLP Lab}},
 title = {Chinese {EmoBank}},
 year = {2026},
 howpublished = {Dataset repository},
 note = {Accessed November 4, 2026},
 url = {https://github.com/NYCU-NLP/Chinese-EmoBank}
}

@misc{qwen2026modelcards,
 author = {{Qwen Team}},
 title = {{Qwen3.5-2B} and {Qwen3.8-27B} Model Cards},
 year = {2026},
 howpublished = {Hugging Face model cards},
 url = {https://huggingface.co/Qwen/Qwen3.5-2B},
 note = {Second model: \url{https://huggingface.co/Qwen/Qwen3.8-27B}}
}

@misc{dair2026emotion,
 author = {{DAIR.AI}},
 title = {Emotion Dataset},
 year = {2026},
 howpublished = {Hugging Face dataset card},
 note = {Accessed November 4, 2026},
 url = {https://huggingface.co/datasets/dair-ai/emotion}
}

@misc{chen2022cped,
 author = {Yirong Chen and Weiquan Fan and Xiaofen Xing and Jianxin Pang and Minlie Huang and Wenjing Han and Qianfeng Tie and Xiangmin Xu},
 title = {{CPED}: A Large-Scale Chinese Personalized and Emotional Dialogue Dataset for Conversational {AI}},
 year = {2022},
 howpublished = {arXiv preprint arXiv:2205.14727},
 url = {https://arxiv.org/abs/2205.14727}
}

@misc{lin2024chinese,
 author = {Cheng-Yen Lin},
 title = {Chinese-Emotion: Fine-grained Emotion Classification Model for Traditional Chinese},
 year = {2024},
 howpublished = {Hugging Face model repository},
 url = {https://huggingface.co/Johnson8187/Chinese-Emotion-Small}
}

@article{lee2022chinese,
 author = {Lung-Hao Lee and Jian-Hong Li and Liang-Chih Yu},
 title = {Chinese EmoBank: Building Valence-Arousal Resources for Dimensional Sentiment Analysis},
 journal = {ACM Transactions on Asian and Low-Resource Language Information Processing},
 year = {2022}, volume = {21}, number = {4}, pages = {65:1--65:18},
 doi = {10.1145/3489141}
}

@inproceedings{marone2026mmbert,
  title = {{mmBERT: A Modern Multilingual Encoder with Annealed Language Learning}},
  author = {Marc Marone and Orion Weller and William Fleshman and Eugene Yang and Dawn Lawrie and Benjamin Van Durme},
  booktitle = {Proceedings of the 43rd International Conference on Machine Learning},
  year = {2026},
  url = {https://proceedings.mlr.press/v306/marone26a.html},
  volume = {306},
  pages = {86768--86783}
}

@inproceedings{he2023debertav3,
  title = {{DeBERTaV3: Improving DeBERTa using ELECTRA-Style Pre-Training with Gradient-Disentangled Embedding Sharing}},
  author = {Pengcheng He and Jianfeng Gao and Weizhu Chen},
  booktitle = {International Conference on Learning Representations},
  year = {2023},
  url = {https://arxiv.org/abs/2111.09543}
}

@inproceedings{liu2024emollms,
  title = {{EmoLLMs: A Series of Emotional Large Language Models and Annotation Tools for Comprehensive Affective Analysis}},
  author = {Zhiwei Liu and Kailai Yang and Tianlin Zhang and Qianqian Xie and Sophia Ananiadou},
  booktitle = {Proceedings of the 30th ACM SIGKDD Conference on Knowledge Discovery and Data Mining},
  year = {2024},
  url = {https://arxiv.org/abs/2401.08508},
  doi = {10.1145/3637528.3671552}
}

@inproceedings{sampath-etal-2025-seer,
    title = "{SEER}: The Span-based Emotion Evidence Retrieval Benchmark",
    author = "Sampath, Aneesha  and
      Aran, Oya  and
      Mower Provost, Emily",
    editor = "Inui, Kentaro  and
      Sakti, Sakriani  and
      Wang, Haofen  and
      Wong, Derek F.  and
      Bhattacharyya, Pushpak  and
      Banerjee, Biplab  and
      Ekbal, Asif  and
      Chakraborty, Tanmoy  and
      Singh, Dhirendra Pratap",
    booktitle = "Proceedings of the 14th International Joint Conference on Natural Language Processing and the 4th Conference of the {A}sia-Pacific Chapter of the {A}ssociation for {C}omputational {L}inguistics",
    month = dec,
    year = "2025",
    address = "Mumbai, India",
    publisher = "The Asian Federation of Natural Language Processing and The Association for Computational Linguistics",
    url = "https://aclanthology.org/2025.findings-ijcnlp.76/",
    doi = "10.18653/v1/2025.findings-ijcnlp.76",
    pages = "1248--1267",
    ISBN = "979-8-89176-303-6"
}

@inproceedings{alhuzali-ananiadou-2021-spanemo,
    title = "{S}pan{E}mo: Casting Multi-label Emotion Classification as Span-prediction",
    author = "Alhuzali, Hassan  and
      Ananiadou, Sophia",
    editor = "Merlo, Paola  and
      Tiedemann, Jorg  and
      Tsarfaty, Reut",
    booktitle = "Proceedings of the 16th Conference of the {E}uropean Chapter of the {A}ssociation for {C}omputational {L}inguistics: Main Volume",
    month = apr,
    year = "2021",
    address = "Online",
    publisher = "Association for Computational Linguistics",
    url = "https://aclanthology.org/2021.eacl-main.135/",
    doi = "10.18653/v1/2021.eacl-main.135",
    pages = "1573--1584"
}

@inproceedings{wang-etal-2026-emotion,
    title = "Emotion Understanding in Streaming Video with Trajectory-Aware Reliability",
    author = "Wang, Qingsong  and
      Lei, Qigong  and
      Wang, Zitong  and
      Yu, Bohan  and
      Dong, Zhiang  and
      Liu, Jian  and
      Wang, Weiqiang  and
      Yao, Chang  and
      Chen, Jingyuan",
    editor = "Lee, Hung-Yi  and
      Dev, Sunipa  and
      Li, Junyi Jessy  and
      Elliott, Desmond",
    booktitle = "Proceedings of the 2026 Conference on Empirical Methods in Natural Language Processing",
    month = oct,
    year = "2026",
    address = "Budapest, Hungary",
    publisher = "Association for Computational Linguistics",
    url = "https://aclanthology.org/2026.emnlp-main.554/",
    doi = "10.18653/2026.emnlp-main.554",
    pages = "12710--12728",
    ISBN = "979-8-89176-459-0"
}

@inproceedings{maheswaran-desarkar-2026-unified,
    title = "A Unified View on Emotion Representation in Large Language Models",
    author = "Maheswaran, Aishwarya  and
      Desarkar, Maunendra Sankar",
    editor = "Demberg, Vera  and
      Inui, Kentaro  and
      Marquez, Llu{\'i}s",
    booktitle = "Proceedings of the 19th Conference of the {E}uropean Chapter of the {A}ssociation for {C}omputational {L}inguistics (Volume 1: Long Papers)",
    month = mar,
    year = "2026",
    address = "Rabat, Morocco",
    publisher = "Association for Computational Linguistics",
    url = "https://aclanthology.org/2026.eacl-long.165/",
    doi = "10.18653/v1/2026.eacl-long.165",
    pages = "3589--3610",
    ISBN = "979-8-89176-380-7"
}

@misc{zhang2025decoding,
  title = {Decoding Emotion in the Deep: A Systematic Study of How {LLMs} Represent, Retain, and Express Emotion},
  author = {Jingxiang Zhang and Lujia Zhong},
  year = {2025},
  howpublished = {arXiv preprint arXiv:2510.04064},
  url = {https://arxiv.org/abs/2510.04064}
}
\appendix
\section{DH-MCR Training and Evaluation Details}
\label{app:dhmcr-details}
\begin{figure*}[p]
\centering\includegraphics[width=.97\textwidth]{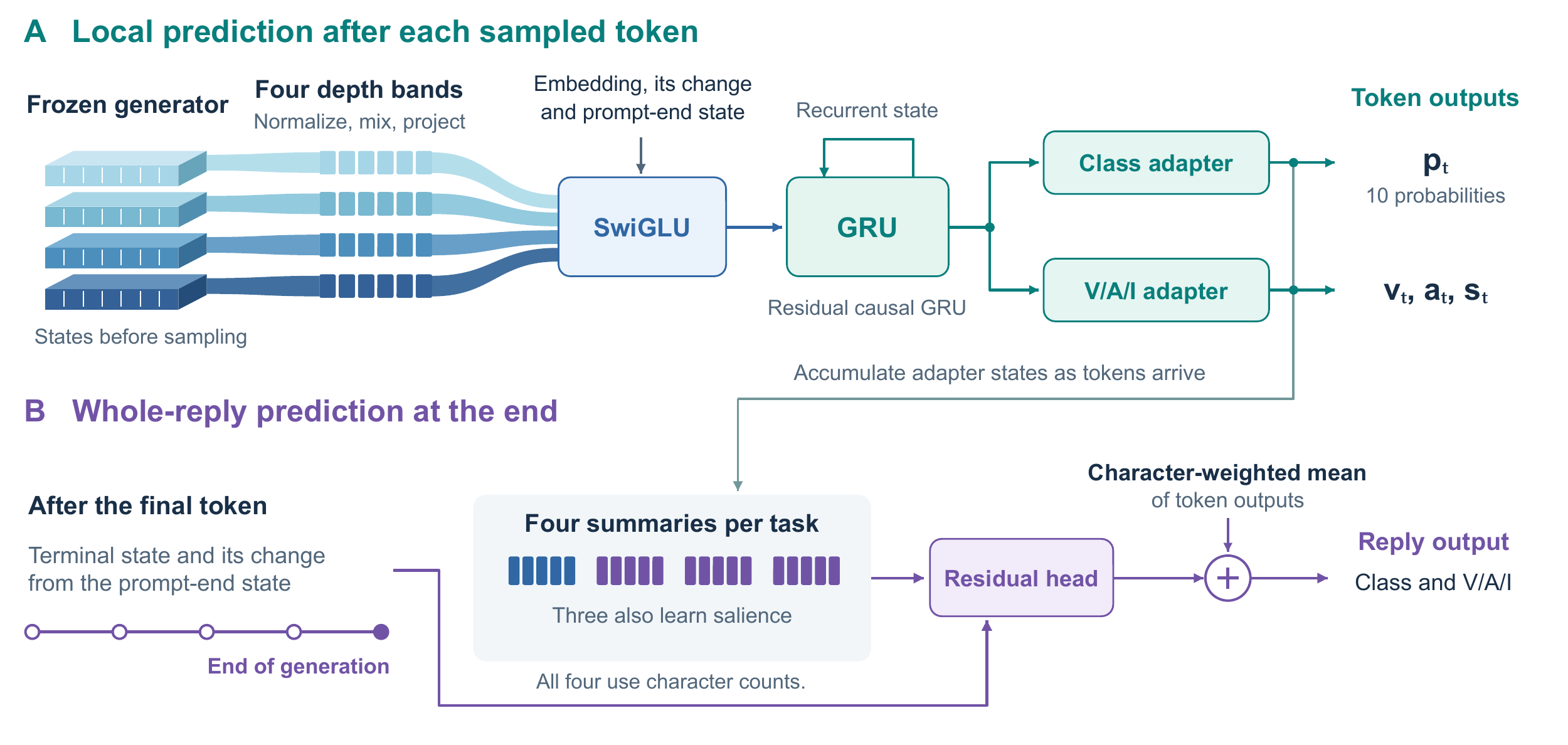}
\caption{DH-MCR computes local and complete-reply predictions on different schedules. Only the terminal readout requires the state after the final reply token.}
\label{fig:training}\end{figure*}

Figure~\ref{fig:training} shows the components of DH-MCR and when each prediction is made.

\paragraph{Layers.}
With one-based indices, the depth bands are $\{10,12\},\{14,15\},\{16,18\},\{21,24\}$ of the 24 layers in Qwen3.5-2B, $13, 19, 25, 32$ of the 32 layers in Llama-3.1-8B, and $27, 38, 49, 64$ of the 64 layers in Qwen3.8-27B. For a prompt of length $L$, the first reply token uses the hidden state at zero-based position $L-1$. Streaming and full-sequence forward passes agree within $3\times10^{-6}$ on the five benchmark inputs we checked at 2B and 27B. The running summaries are rescaled by a running maximum for numerical stability.

\paragraph{Local training data.}
The 11,300 local training replies comprise 10,300 original replies and 1,000 additional replies labeled with a five-example prompt. All were labeled offline from the complete reply by \texttt{gpt-6.1-sol}, and no teacher is called at inference. Valence--arousal supervision uses 978 English EmoBank texts (148 for development) and 2,416 Chinese CVAT texts (552 for development). Public ratings supervise one prediction per text. Each loss component has its own mask, so a missing label is never treated as neutral or zero.

\paragraph{Schedule and selection.}
Stage~1 runs for 1,500 updates at 2B and 1,200 at 27B on 24,063 and 15,063 cached public records. Stage~2 runs for 3,000 and 2,250 updates, with eight original and eight additional replies per batch alongside public replay. It minimizes
\begin{align*}
\mathcal{L} ={}& 1.35\,\mathcal{L}^{\mathrm{tok}}_{\mathrm{cls}} + 0.08\,\mathcal{L}^{\mathrm{tok}}_{\mathrm{neu}} + 1.15\,\mathcal{L}^{\mathrm{tok}}_{\mathrm{dim}}\\
&+ 0.75\,\big(\mathcal{L}^{\mathrm{rep}}_{\mathrm{cls}} + 0.10\,\mathcal{L}^{\mathrm{rep}}_{\mathrm{neu}} + \mathcal{L}^{\mathrm{rep}}_{\mathrm{dim}}\big)\\
&+ 1.05\,\mathcal{L}_{\mathrm{pub}} + 0.08\,\mathcal{L}_{\mathrm{align}},
\end{align*}
where \textit{tok} and \textit{rep} denote token and reply predictions. $\mathcal{L}_{\mathrm{cls}}$ is soft cross-entropy with a class-prior adjustment, $\mathcal{L}_{\mathrm{neu}}$ is binary non-neutral detection, and $\mathcal{L}_{\mathrm{dim}}$ is masked absolute-error regression plus a concordance-correlation term with weight 0.25. $\mathcal{L}_{\mathrm{pub}}$ is the Stage~1 objective, and $\mathcal{L}_{\mathrm{align}}$ is a cosine loss for predicting the aggregated state after the current token. Development data select updates 2,250 and 1,575. Selection considers local and whole-reply F1, public classification F1, and dimensional error. Stage~3 refines the whole-reply readout for 400 and 320 updates and may keep the initial parameters. The temperature is set by likelihood on public development data, and class biases by cross-fitting over prompt groups of the local development set.

\paragraph{Scoring.}
A prediction made at a token boundary is assigned to the characters which that token reveals. For equal-token scoring we project the spans onto the Qwen3.5-2B tokenizer. This gives 109,508 positions, of which 109,464 add visible text and are scored. Thirty-two tokens cross a category boundary and take their majority category. Whole-reply references use the category with the largest share of characters, with ties broken by the fixed category order, and average each dimension over its rated characters.

\section{Annotation Details}
\label{app:annotation}
\paragraph{Procedure.}
The three annotators, two for the reference labels and one for the independent labels, are colleagues at the authors' organization and native speakers of Chinese. None is an author. They annotated during paid working hours and knew that the labels would be used for research. Annotators label the emotion expressed by the current speaker, including fictional characters who speak directly. The topic, the user's mood, and quoted emotion do not transfer to the speaker. Valence uses the values $-1, -0.5, 0, 0.5, 1$, and arousal and intensity use $0, 0.25, 0.5, 0.75, 1$. Any dimension may be left empty. Replies have 196 characters on average (range 48--2,537). In the 700 generated dialogues, the proposal and the final annotation assign the same category to 89\% of characters, averaged over replies. An author then set 151 missing neutral dimensions to zero and resolved three spans flagged for review.

\paragraph{Independent annotation.}
We drew 150 of the 990 replies that did not serve as prompt demonstrations, stratified by source and spread systematically over dominant emotion and length with a fixed seed. They cover 125 prompt families. The second annotator worked from the written category definitions and five worked examples that were also given to the proposing model, saw no labels or suggestions for the sampled replies, and first completed five practice replies that we do not count. Unmarked text counts as neutral. The annotator marked 267 spans where the reference has 473. Intervals resample prompt families 2,000 times.

Table~\ref{tab:independent-emotion} gives agreement per emotion. The largest disagreement is reference concern read as neutral, with 11.3\% of all characters, followed by neutral read as anger (3.4\%). Agreement on the binary question of whether any emotion is expressed is 67.8\% ($\kappa=0.37$ [0.28, 0.45]), and agreement on the dominant emotion of the reply is 60.0\% ($\kappa=0.41$ [0.29, 0.52]). Where both annotations mark an emotion, correlations are 0.54 for valence, 0.30 for arousal, and 0.34 for intensity. The median time per reply was 46 seconds. It fell from 95 seconds in the first 50 replies to 27 in the last 50, and $\kappa$ was 0.43, 0.42, and 0.34 in the three consecutive blocks of 50. The annotator gave arousal and intensity the same value in every span, so the two correlations are not separate evidence.

Table~\ref{tab:independent-systems} scores whole-reply predictions against both annotations. Under the independent labels, the 27B readout exceeds mmBERT by 8.0 points in accuracy [0.6, 15.4] and 12.8 in macro-F1 [3.4, 21.2]. The 2B readout does not differ reliably from mmBERT (+2.7 [$-$5.1, 10.1] and +2.3 [$-$5.5, 10.2]). Both findings match the reference labels. Macro-F1 is unstable here because joy, fear, surprise, and curiosity are each dominant in at most three replies under the independent labels.
\begin{table}[t]
\centering\footnotesize\setlength{\tabcolsep}{4pt}
\begin{tabular}{lrrr}\toprule
Emotion & Reference share & Second share & F1\\\midrule
neutral & 45.8 & 59.0 & 69.3\\
concern & 15.0 & 6.6 & 24.0\\
anger & 11.8 & 15.9 & 67.7\\
joy & 6.1 & 2.6 & 37.9\\
sadness & 4.7 & 4.7 & 43.5\\
curiosity & 4.4 & 1.9 & 39.7\\
confusion & 3.5 & 3.6 & 56.4\\
disgust & 3.5 & 4.4 & 50.8\\
fear & 3.0 & 0.6 & 18.8\\
surprise & 2.3 & 0.7 & 23.5\\
\bottomrule\end{tabular}
\caption{Character-level agreement between the reference and the second annotator on 150 replies, with equal reply weight. Shares are percentages of characters; F1 (\%) treats one annotation as reference for the other and is symmetric.}
\label{tab:independent-emotion}
\end{table}
\begin{table}[t]
\centering\footnotesize\setlength{\tabcolsep}{4pt}
\begin{tabular}{lrrrr}\toprule
 & \multicolumn{2}{c}{Reference} & \multicolumn{2}{c}{Independent}\\
\cmidrule(lr){2-3}\cmidrule(lr){4-5}
Method & Acc. & F1 & Acc. & F1\\\midrule
mDeBERTa prefix-128 & 56.0 & 26.8 & 52.7 & 16.1\\
mmBERT prefix-128 & 56.7 & 35.2 & 60.0 & 24.6\\
Qwen3.5-2B DH-MCR & 60.7 & 43.0 & 62.7 & 26.9\\
Qwen3.8-27B DH-MCR & \textbf{68.0} & \textbf{54.1} & \textbf{68.0} & \textbf{37.4}\\
\bottomrule\end{tabular}
\caption{Whole-reply scores (\%) on the 150 doubly annotated replies against the model-assisted reference and against the independent annotation.}
\label{tab:independent-systems}
\end{table}

\paragraph{Effect of model-assisted labels.}
Table~\ref{tab:double-annotator} scores systems against both annotation passes over the 36 replies described in Section~\ref{sec:agreement}. Every readout has higher macro-F1 than mmBERT under either pass, by 4.5 to 10.8 points. Scores are lower against the unassisted pass, and the order of the readouts changes. In accuracy, mmBERT exceeds the 8B and 27B readouts under the unassisted pass. With 36 replies, we treat this as a check on the direction of the result and not as a ranking.
\begin{table}[t]
\centering\footnotesize\setlength{\tabcolsep}{4pt}
\begin{tabular}{lrrrr}\toprule
 & \multicolumn{2}{c}{Assisted} & \multicolumn{2}{c}{Unassisted}\\
\cmidrule(lr){2-3}\cmidrule(lr){4-5}
Method & Acc. & F1 & Acc. & F1\\\midrule
mDeBERTa prefix-128 & 69.65 & 35.50 & 67.64 & 34.88\\
mmBERT prefix-128 & 74.75 & 37.06 & \textbf{71.23} & 35.47\\
Qwen3.5-2B DH-MCR & \textbf{78.87} & 47.43 & 69.21 & 39.98\\
Llama-3.1-8B DH-MCR & 74.37 & 46.59 & 70.82 & \textbf{43.05}\\
Qwen3.8-27B DH-MCR & 78.13 & \textbf{47.81} & 68.43 & 41.86\\
\bottomrule\end{tabular}
\caption{Character-aligned scores (\%) on 36 replies against the model-assisted reference and an earlier unassisted pass by the same reviewer.}
\label{tab:double-annotator}
\end{table}

\paragraph{Excluding prompt demonstrations.}
Ten evaluation replies served as demonstrations in the prompts that labeled training data or proposed evaluation labels. Without them, macro-F1 on the remaining 990 replies is 53.12 for the 27B readout, 48.46 at 2B, and 46.85 for mmBERT. The differences from mmBERT are 6.27 [4.23, 8.37] and 1.62 [$-$0.45, 3.75], close to those on all replies.

\section{Whole-Reply Readout}
\label{app:whole-readout}
Table~\ref{tab:whole-readout-ablation} compares the terminal readout with character-weighted pooling of the same token predictions. The state after the final token accounts for most of the gain in valence. Learned salience helps on MELD and BRIGHTER at 27B, but removing it improves both at 2B, so its value depends on the backbone.
\begin{table}[t]
\centering\footnotesize\setlength{\tabcolsep}{3.2pt}
\begin{tabular}{@{}llrrrr@{}}\toprule
 & Whole-reply readout & SA$\uparrow$ & MELD$\uparrow$ & BR$\uparrow$ & CVAS$\downarrow$\\\midrule
2B & Pooled tokens & 47.32 & 28.91 & 39.65 & .2382\\
 & Terminal & \textbf{48.34} & 31.10 & 43.42 & \textbf{.2078}\\
 & $-$ final state & 46.13 & 29.88 & 44.25 & .2411\\
 & $-$ salience & 47.22 & \textbf{31.54} & \textbf{46.78} & .2117\\
\addlinespace[2pt]
27B & Pooled tokens & 55.54 & 33.19 & 50.55 & .2186\\
 & Terminal & 56.04 & \textbf{37.91} & \textbf{51.60} & \textbf{.1985}\\
 & $-$ final state & 55.88 & 35.83 & 48.54 & .2156\\
 & $-$ salience & \textbf{56.80} & 36.68 & 48.06 & .2007\\
\bottomrule\end{tabular}
\caption{Whole-reply readouts over identical token predictions: macro-F1 on \dataset{} (SA), MELD, and BRIGHTER (BR), and valence MAE on CVAS.}
\label{tab:whole-readout-ablation}
\end{table}

\paragraph{One label for every character.}
Section~\ref{sec:local} assigns each system's whole-reply label to all characters of the reply. This gives 49.94 accuracy and 31.44 macro-F1 for mmBERT, 53.98 and 40.02 for the 2B readout, and 57.77 and 44.84 for the 27B readout. The best-fitting label per reply, chosen with the reference, gives 68.65 and 58.21. Its accuracy is above that of per-token tracking (63.11 at 27B), so tracking is not yet as accurate as a perfect summary. Intervals for the differences in Section~\ref{sec:local} resample prompt families 1,000 times.

\section{Generation-Time Measurements}
\label{app:http}
Table~\ref{tab:length-scaling} gives the measurements behind Figure~\ref{fig:time-saved}. Decoding is greedy with batch size one. Time runs from the first backbone call to outputs that are ready on the CPU, and excludes model loading. Table~\ref{tab:cap-controls} reports an earlier control run without external encoders.

\begin{table*}[t]
\centering\footnotesize\setlength{\tabcolsep}{2.5pt}
\begin{tabular}{lrrrrrrrrr}\toprule
Size & Cap & Tok & Text & DH-MCR & XLM-R & mmBERT & mDeBERTa & vs.\ mmBERT & vs.\ mDeBERTa\\\midrule
2B & 64 & 64.0 & 1.432 & 1.534 & 1.744 & 2.010 & 2.169 & $-$0.476\,s ($-$23.7\%) & $-$0.635\,s ($-$29.3\%)\\
2B & 128 & 114.4 & 2.271 & 2.469 & 2.818 & 3.267 & 3.543 & $-$0.798\,s ($-$24.4\%) & $-$1.074\,s ($-$30.3\%)\\
2B & 256 & 185.2 & 3.697 & 3.932 & 4.553 & 5.336 & 5.723 & $-$1.404\,s ($-$26.3\%) & $-$1.791\,s ($-$31.3\%)\\
2B & 512 & 241.3 & 4.806 & 5.188 & 6.080 & 6.960 & 7.505 & $-$1.772\,s ($-$25.5\%) & $-$2.317\,s ($-$30.9\%)\\
\addlinespace[2pt]
27B & 64 & 64.0 & 4.246 & 4.395 & 4.568 & 4.839 & 5.004 & $-$0.444\,s ($-$9.2\%) & $-$0.609\,s ($-$12.2\%)\\
27B & 128 & 115.2 & 7.656 & 7.972 & 8.230 & 8.831 & 9.042 & $-$0.859\,s ($-$9.7\%) & $-$1.070\,s ($-$11.8\%)\\
27B & 256 & 175.1 & 11.463 & 11.804 & 12.455 & 13.193 & 13.519 & $-$1.389\,s ($-$10.5\%) & $-$1.715\,s ($-$12.7\%)\\
\bottomrule\end{tabular}
\caption{End-to-end generation time in seconds over 15 development prompts on one NVIDIA H200 (525 trials). Tok is the mean number of generated tokens. The right columns give the time saved by DH-MCR relative to each prefix-128 encoder.}
\label{tab:length-scaling}
\end{table*}
\begin{table*}[t]
\centering\small
\begin{tabular}{lrrrrrr}\toprule
Size & Token cap & Mean tokens & Text (s) & Earlier GRU (s) & DH-MCR (s) & Added (\%)\\\midrule
2B & 32 & 30.0 & 0.692 & 0.720 & 0.748 & +8.10\\
2B & 128 & 67.3 & 1.535 & 1.615 & 1.658 & +7.99\\
2B & 256 & 110.0 & 2.523 & 2.616 & 2.663 & +5.57\\
27B & 32 & 32.0 & 2.519 & 2.523 & 2.612 & +3.67\\
27B & 128 & 70.0 & 5.412 & 5.524 & 5.577 & +3.04\\
27B & 256 & 112.7 & 8.707 & 8.834 & 8.987 & +3.22\\
\bottomrule\end{tabular}
\caption{Generation time in seconds from a separate run with three prompts and five repeats. Earlier GRU is the simpler readout of Appendix~\ref{app:earlier}. Added is the overhead of DH-MCR relative to text alone. Backbone precision is FP32 at 2B and BF16 at 27B.}
\label{tab:cap-controls}\end{table*}

\section{Public VA Sources and Overlap Audit}
\label{app:va-final}
\paragraph{Data recovery and units.}
English EmoBank contains 10,062 records with official splits (8,062/1,000/1,000). Because SemEval metadata groups 1,192 officially split headlines (956/118/118) under a collection label rather than a single article, correcting this grouping while preserving MASC documents, official held-out membership, related-headline clusters, and protected-text exclusions yields 978 training and 148 development records (including the original 63/32; one protected overlap excluded). CVAT contains 2,969 released IDs; removing one duplicate leaves 2,416 training and 552 development texts. Human SAM mean scores are mapped via $V=(V_{1:9}-5)/4$ and $A=(A_{1:9}-1)/8$. Combined public pools provide 3,331/668 added training/development records.

\paragraph{Containment and near-duplicate audit.}
Before adaptation, normalized whole-text audits checked exact matches, containment ($\ge 20$ chars), and near matches (length ratio $\ge 0.85$, similarity $\ge 0.90$). A finalization audit additionally checked every CVAT/CVAS pair for containment with no minimum length and compared 3,365 punctuation-delimited CVAT sentence spans against all 2,583 CVAS records (retaining the 2,583-record fixed export). Normalization (NFKC, case folding, Traditional-to-Simplified conversion, alphanumeric filtering) was used solely for auditing. One 7-character CVAS record (926) is contained within training text CVAT 1846; no sentence near-matches met the declared threshold. The full test set defines the primary comparison; excluding record 926 leaves all comparison directions unchanged.

\section{Encoder and Llama-2 Comparisons}
\label{app:new-baselines}
\begin{table*}[t]
\centering\small\setlength{\tabcolsep}{4pt}
\begin{tabular}{lrrrrrr}
\toprule
Method & Char.F1 & Token.F1 & Whole.F1 & V MAE & V $r$ & V CCC\\
\midrule
mmBERT & 46.94 & 47.04 & 36.71 & 0.2006 & 0.7234 & 0.5853\\
mDeBERTa & 42.11 & 41.92 & 34.07 & 0.2431 & 0.6149 & 0.4559\\
EmoLLaMA five-shot & \NA & \NA & 20.38 & 0.2505 & 0.5023 & 0.4993\\
2B DH-MCR & 48.79 & 48.82 & 48.34 & 0.2078 & 0.7321 & 0.5645\\
27B DH-MCR & 53.34 & 53.42 & 56.04 & 0.1985 & 0.7659 & 0.5996\\
\midrule
Method & A MAE & A $r$ & A CCC & \multicolumn{3}{l}{CVAS valid outputs}\\
\midrule
mmBERT & 0.1220 & 0.3481 & 0.2276 & \multicolumn{3}{l}{2,583/2,583}\\
mDeBERTa & 0.1241 & 0.3388 & 0.1329 & \multicolumn{3}{l}{2,583/2,583}\\
EmoLLaMA five-shot & 0.3532 & 0.2334 & 0.0574 & \multicolumn{3}{l}{2,426/2,583}\\
2B DH-MCR & 0.1245 & 0.3148 & 0.1850 & \multicolumn{3}{l}{2,583/2,583}\\
27B DH-MCR & 0.1222 & 0.3620 & 0.2210 & \multicolumn{3}{l}{2,583/2,583}\\
\bottomrule\end{tabular}
\caption{DH-MCR and additional baselines. Distinct local scoring units and CVAS dimensional metrics. F1 is percent. All new encoders use fixed VA step 2,000. EmoLLaMA continuous metrics use only valid outputs and are not full-coverage estimates.}
\label{tab:new-baselines-detail}\end{table*}

\paragraph{Model identities and training.}
mmBERT-base \citep{marone2026mmbert} and mDeBERTa-v3-base \citep{he2023debertav3} are paired with our common width-256 GELU ten-class + V/A/I head (attention-masked mean pooling for mmBERT; CLS state for mDeBERTa), totaling 307,139,853 and 278,418,957 jointly trainable parameters. Both use FP32 (TF32 disabled) and AdamW ($2\times10^{-5}$, weight decay 0.01, grad clip 1.0) across four GPUs without changing global batch or loss. Stage~1 uses eight public records per update (384-target/120-context windows, visible-character pooling); Stage~2 uses four original and four teacher-labeled local replies (up to 128 supervised positions each). Development checks every 100 updates select Stage~1/2 steps 800/1,300 (mmBERT) and 900/1,600 (mDeBERTa), from which 2,000-step expanded-VA adaptation runs (16,000 local and 4,000 public draws over 1,846 unique public texts) using the same trace and relative retention guards as XLM-R. Neither encoder produced an eligible VA checkpoint under the original retention rule (mmBERT pre-adaptation local F1 64.68\%, floor 64.18\%; mDeBERTa 62.84\%/62.34\%); both fixed-budget 2,000-step checkpoints are retained in the main tables.

\paragraph{Tokenizer, execution, and sensitivity checks.}
mDeBERTa preserves SentencePiece normalization and uses its published effective embedding without duplicating the auxiliary pretraining residual. Single- vs.\ four-GPU agreement was verified prior to training. Excluding the single contained CVAS item (926) gives mmBERT V/A MAE 0.20058/0.12199 and mDeBERTa 0.24316/0.12406 on 2,582 records, preserving all rankings. Cumulative GPU preparation/training/dev times were 11,355.08\,s (mmBERT) and 12,954.91\,s (mDeBERTa); test inference took 512.47/561.38\,s, and EmoLLaMA 1,294.93\,s.

\paragraph{Llama-2 (EmoLLaMA-7B) cross-architecture comparison.}
In addition to Llama-3.1-8B-Instruct in the main tables, we also evaluate frozen Llama-2-7B using \textbf{EmoLLaMA-chat-7B} \citep{liu2024emollms}, an affective instruction-tuned Llama-2 backbone. Comparing DH-MCR (7.35M parameters, one-based layers $\{13, 19, 25, 32\}$) directly against five-shot prompting on the exact same frozen EmoLLaMA-7B weights controls for affective pretraining. Across 9,035 complete-text inputs, five-shot EmoLLaMA-7B fails the strict JSON parser on 744 outputs (13/1,000 \dataset{}, 435/2,610 MELD, 157/2,583 CVAS, 139/2,842 BRIGHTER); classification retains failures in denominators while continuous metrics cover valid subsets (987/1,000 and 2,426/2,583). As summarized in Table~\ref{tab:llama2-appendix}, attaching DH-MCR to frozen EmoLLaMA-7B improves whole-reply macro-F1 on \dataset{} by +28.56 points (48.94\% vs.\ 20.38\%), raises MELD macro-F1 by +7.89 points (32.22\% vs.\ 24.33\%, surpassing mmBERT), raises six-class BRIGHTER F1 by +20.69 points (46.51\% vs.\ 25.82\%), cuts CVAS arousal MAE by 65\% (0.1238 vs.\ 0.3532$^\dagger$) at 100\% coverage, and also yields per-token output (45.90\% local F1, 0.1994/0.1040/0.1367 V/A/I MAE).

\begin{table*}[t]
\centering\footnotesize\setlength{\tabcolsep}{3pt}
\resizebox{\linewidth}{!}{%
\begin{tabular}{lrrrrrrrrrrr}\toprule
 & \multicolumn{4}{c}{\dataset{} Local} & \multicolumn{3}{c}{\dataset{} Whole} & \multicolumn{4}{c}{Public Benchmarks}\\
\cmidrule(lr){2-5}\cmidrule(lr){6-8}\cmidrule(lr){9-12}
Method (Llama-2-7B) & Acc & F1 & V MAE & A MAE & Acc & F1 & V MAE & MELD F1 & BR6 & CVAS V & CVAS A\\\midrule
EmoLLaMA-7B five-shot & \NA & \NA & \NA & \NA & 19.60 & 20.38 & 0.2819$^{\dagger}$ & 24.33 & 25.82 & 0.2505$^{\dagger}$ & 0.3532$^{\dagger}$\\
EmoLLaMA-7B DH-MCR & 58.20 & 45.90 & 0.1994 & 0.1040 & 62.40 & 48.94 & 0.1325 & 32.22 & 46.51 & 0.2383 & 0.1238\\
\bottomrule\end{tabular}}
\caption{Cross-architecture transfer on frozen Llama-2-7B (EmoLLaMA-chat-7B): five-shot prompting vs.\ DH-MCR on identical weights. $\dagger$ denotes valid prompted subsets (987/1,000 on \dataset{}; 2,426/2,583 on CVAS). Local intensity MAE for EmoLLaMA-7B DH-MCR is 0.1367 (whole-reply A/I MAE 0.0688/0.0961; MELD Acc 40.77\%; BRIGHTER F1(5) 48.28\%).}
\label{tab:llama2-appendix}
\end{table*}

\section{English EmoBank Test}
\label{app:public-extra}
Table~\ref{tab:emobank} reports the official EmoBank test split, which has no overlap with the EmoBank texts used for training and development. For arousal, mmBERT has the lowest error and mDeBERTa the highest correlation, and all correlations are low.
\begin{table}[t]
\centering\footnotesize\setlength{\tabcolsep}{4pt}
\begin{tabular}{lrrrr}\toprule
 & \multicolumn{2}{c}{Valence} & \multicolumn{2}{c}{Arousal}\\
\cmidrule(lr){2-3}\cmidrule(lr){4-5}
Method & MAE$\downarrow$ & $r$$\uparrow$ & MAE$\downarrow$ & $r$$\uparrow$\\\midrule
mDeBERTa prefix-128 & 0.1128 & 0.643 & 0.2643 & \textbf{0.310}\\
mmBERT prefix-128 & 0.1024 & 0.661 & \textbf{0.1438} & 0.244\\
Qwen3.5-2B DH-MCR & 0.1030 & 0.639 & 0.2000 & 0.250\\
Llama-3.1-8B DH-MCR & \textbf{0.0906} & \textbf{0.713} & 0.1861 & 0.223\\
Qwen3.8-27B DH-MCR & 0.0941 & 0.678 & 0.1446 & 0.254\\
\bottomrule\end{tabular}
\caption{Dimensional prediction on the English EmoBank test split (1,000 sentences).}
\label{tab:emobank}
\end{table}

\section{Earlier Design Studies}
\label{app:earlier}
Before DH-MCR, we studied simpler readouts with hidden width 256 on the last hidden state and the token embedding. These runs informed the final design and are not directly comparable to the main results, because they predate the expanded valence--arousal supervision.

\paragraph{Update frequency.}
Table~\ref{tab:updates1000} replays the same predictions with fewer updates and holds the last prediction in between. Local F1 falls sharply even when updates follow sentence boundaries.
\begin{table*}[t]
\centering\small
\setlength{\tabcolsep}{4pt}
\begin{tabular}{llrrrrr}
\toprule
Model & Update & Char. F1 & Concern R & V MAE & A MAE & I MAE\\
\midrule
2B & Each token & 42.83 & 38.50 & 0.2315 & 0.1105 & 0.1472\\
2B & Every 32 tokens & 25.32 & 22.82 & 0.2485 & 0.1406 & 0.1867\\
2B & Every 64 tokens & 14.18 & 6.89 & 0.2468 & 0.1602 & 0.2073\\
2B & Sentence boundary & 30.70 & 30.08 & 0.2460 & 0.1222 & 0.1651\\
27B & Each token & 45.21 & 34.65 & 0.2262 & 0.1093 & 0.1432\\
27B & Every 32 tokens & 26.56 & 20.49 & 0.2448 & 0.1393 & 0.1840\\
27B & Every 64 tokens & 14.65 & 6.22 & 0.2459 & 0.1593 & 0.2059\\
27B & Sentence boundary & 31.63 & 24.86 & 0.2360 & 0.1201 & 0.1614\\
\bottomrule
\end{tabular}
\caption{Update frequency for the earlier MLP head on \dataset{}. The last prediction is held between updates, starting from neutral. The replay assumes no computation delay.}
\label{tab:updates1000}
\end{table*}

\paragraph{Head type.}
A causal GRU improves local macro-F1 over an MLP by 4.52 points at 2B [2.94, 5.99] and 3.13 points at 27B [1.63, 4.57]. Causal attention trails the GRU at both sizes (Table~\ref{tab:heads}).
\begin{table*}[!t]
\centering\small
\setlength{\tabcolsep}{4pt}
\begin{tabular}{lrrrrrr}
\toprule
Head & Local F1 & Reply F1 & V MAE & A MAE & I MAE & Params (M)\\
\midrule
MLP (2B) & 42.83 & 44.03 & 0.2315 & 0.1105 & 0.1472 & \textbf{1.060}\\
GRU (2B) & \textbf{47.35} & \textbf{47.00} & \textbf{0.2210} & \textbf{0.1049} & \textbf{0.1417} & 1.455\\
Causal attention (2B) & 40.67 & 39.69 & 0.2504 & 0.1116 & 0.1500 & 1.324\\
MLP (27B) & 45.21 & \textbf{48.17} & 0.2262 & 0.1093 & 0.1432 & \textbf{2.646}\\
GRU (27B) & \textbf{48.34} & 46.88 & \textbf{0.2045} & \textbf{0.1066} & \textbf{0.1371} & 3.040\\
Causal attention (27B) & 46.61 & 44.50 & 0.2175 & 0.1074 & 0.1409 & 2.909\\
\bottomrule
\end{tabular}
\caption{Earlier width-256 heads on \dataset{}. Local F1 and V/A/I MAE are character-aligned, and reply F1 uses pooled token predictions. Parameter counts differ.}
\label{tab:heads}
\end{table*}

\paragraph{Training stages.}
Public utterance supervision alone transfers poorly to local tracking, and pretraining on it brings no consistent local gain over training on spans from scratch (Table~\ref{tab:stages}). The ablation without Stage~1 in Table~\ref{tab:component-ablation} agrees.
\begin{table*}[!t]
\centering\small
\setlength{\tabcolsep}{4pt}
\begin{tabular}{lcrrrr}
\toprule
Training condition & Public/local & \multicolumn{2}{c}{Local macro-F1} & \multicolumn{2}{c}{Reply macro-F1}\\
\cmidrule(lr){3-4}\cmidrule(lr){5-6}
 & updates & 2B & 27B & 2B & 27B\\
\midrule
Stage 1 only & 1,000 / 0 & 13.54 & 14.61 & 8.38 & 9.69\\
Stage 1 $\rightarrow$ Stage 2 & 1,000 / 2,000 & 42.83 & \textbf{45.21} & 44.03 & \textbf{48.17}\\
Stage 2 only (fresh head) & 0 / 2,000 & 43.42 & 45.16 & \textbf{44.32} & 46.56\\
Stage 2 only (total updates matched) & 0 / 3,000 & \textbf{43.93} & 45.16 & 43.20 & 46.56\\
\bottomrule
\end{tabular}
\caption{Training stages for the earlier MLP head, in macro-F1 (\%). At 27B both fresh-head budgets select the same checkpoint and are not independent runs.}
\label{tab:stages}
\end{table*}

\end{document}